\documentclass[11pt,a4paper]{article}
\ifdefined\pdfminorversion\pdfminorversion=7\relax\fi

\usepackage{amsmath,amssymb,bm}
\usepackage{microtype}
\usepackage{booktabs}
\usepackage{tabularx}
\usepackage{multirow}
\usepackage{array}
\usepackage{graphicx}
\usepackage{float}
\usepackage{caption}
\usepackage[section]{placeins}
\usepackage{xcolor}
\usepackage[margin=2.2cm]{geometry}
\usepackage{hyperref}
\usepackage{cite}
\hypersetup{colorlinks=true,linkcolor=blue,citecolor=blue,urlcolor=blue}

\graphicspath{{Figure/}}
\newcommand{\NU}{\mathrm{NU}}
\newcommand{\HV}{\mathrm{HV}}
\newcommand{\IGD}{\mathrm{IGD}}
\newcommand{\fluxunit}{10^{19}\,\mathrm{m}^{-2}\,\mathrm{s}^{-1}}
\newcommand{\papertitle}{AI4Plasma IV: Surrogate-Assisted Multiobjective Optimization of Capacitively Coupled Plasma Processing}
\hypersetup{pdftitle={\papertitle},pdfauthor={Hao Yang, Zhenyu Zou, Yufeng Wei}}
\title{\papertitle}
\date{}

\long\def\authorblock{%
\parbox{0.95\textwidth}{\centering
Hao~Yang, Zhenyu~Zou, and Yufeng~Wei$^{*}$\par\vspace{0.8em}
{\small
Theory Lab, Huawei Leibniz Research Center, Shatin, Hong Kong SAR, People's Republic of China\par\vspace{0.4em}
$^{*}$Corresponding author: Yufeng~Wei
(\href{mailto:wei.yufeng@huawei.com}{wei.yufeng@huawei.com})}
}}
\author{\authorblock}

\begin{document}
\maketitle

\begin{abstract}
\normalsize
In semiconductor manufacturing, the demand for high and spatially
uniform etch rates across the wafer motivates efforts to maximize
the mean ion flux while minimizing its radial nonuniformity.
Achieving these objectives calls for the joint optimization of
operating conditions and reactor geometry. However, exploring this design space through
space-filling sampling can require a large number of costly plasma
simulations, while direct solver-based optimization can be time-consuming
due to repeated simulations at successive iterations.
In this work, the effectiveness of surrogate-assisted multiobjective
optimization is investigated for capacitively coupled plasma
processing, with particular emphasis on training data coverage,
surrogate prediction accuracy and the choice of optimization algorithm.
A deep ensemble of geometry-aware Fourier
neural operator (Geo-FNO) models is trained on two-dimensional fluid
simulations to predict plasma fields and wafer ion flux profiles. Among the six
multiobjective optimization algorithms compared in this study,
nondominated sorting differential evolution (NSDE) maintains
exploration of both the high-flux and high-uniformity regimes, achieving
the highest hypervolume (HV) after verification with the fluid solver. However,
designs on the predicted Pareto fronts tend to cluster in regions
sparsely covered by the training data, where surrogate prediction errors
are considerably larger than on the test set. Therefore, an adaptive
sampling strategy combining global exploration with local exploitation
near the predicted Pareto front is investigated.
The results demonstrate that adaptive sampling can improve optimization
performance while substantially reducing training data requirements,
yielding a higher solver-verified HV than the space-filling approach
despite using only one-eighth as many training samples.
These findings provide practical guidance for selecting sampling
strategies and optimization algorithms for surrogate-assisted plasma
process design.
\end{abstract}


\section{Introduction}
\label{sec:introduction}

The fabrication of advanced semiconductor devices with increasingly
complex three-dimensional structures requires precise and uniform
pattern transfer across the wafer. In high-volume manufacturing,
achieving a high etch rate while maintaining good etch uniformity is
essential for improving throughput and
yield~\cite{kanarik2023human,ko2023optimization,oehrlein2024future}.
Capacitively coupled plasmas (CCPs) are widely used in semiconductor
etching, where positive ions accelerated through the plasma sheath
facilitate the anisotropic removal of
materials~\cite{coburn1979ion,donnelly2013etching}. The ion flux
incident on the wafer is one of the key quantities governing the
etching process. In the ion-limited regime, a higher ion flux
promotes material removal, whereas spatial variations in the ion
flux can lead to nonuniform etching across the
wafer~\cite{huard2018uniformity,jeong2023contribution}. Consequently,
achieving a high mean ion flux with low radial nonuniformity is an
important objective in plasma process development.

In CCPs, the operating conditions and reactor geometry jointly shape the ion flux profile across the wafer. 
Previous experimental and numerical studies have shown that variations in gas
pressure and radio-frequency (RF) excitation can affect both the
magnitude and the radial distribution of the ion
flux~\cite{godyak1991ion,perret2003ion,zhang2015uniformity,schulenberg2021validation}.
Further control over ion bombardment can be achieved through
dual-frequency excitation~\cite{zhou2025parameter}, voltage waveform
tailoring~\cite{bruneau2014asymmetry} and changes in gas
composition~\cite{dong2025multiscale}. From the perspective of reactor
design, the electrode spacing and dimensions influence the radial
distribution of the
plasma~\cite{liang2015uniformity,zhou2022chamber}, while the focus-ring
geometry provides a means of controlling the local ion flux near the
wafer edge~\cite{kim2019kinetics,cheon2024flux}. Furthermore, the effects
of operating conditions and reactor geometry are closely related.
Ref.~\cite{liang2015uniformity} reported that both
increasing the RF power and decreasing the electrode gap enhanced the
ion flux peak near the electrode edge. Ref.~\cite{yang2026ai4plasma}
also showed that the effect of electrode spacing on the radial uniformity
of the ion density near the wafer depends on the operating conditions. These
findings motivate the joint optimization of operating conditions and
reactor geometry to achieve a high and uniform ion flux across the wafer.

A prerequisite for the joint optimization of operating conditions and
reactor geometry is the accurate and efficient prediction of plasma
characteristics over a wide range of design parameters. Experimental
measurements provide the most direct assessment of plasma characteristics
under actual processing conditions~\cite{perret2003ion,sharma2014wafer}.
However, extensive experimental investigations are costly and
time-consuming, particularly when modifications to the reactor geometry
are required~\cite{kanarik2023human,ko2023optimization}. Numerical
simulations based on fluid, kinetic and hybrid models offer an alternative
approach to obtaining spatially resolved plasma fields and particle fluxes
at the wafer~\cite{vandijk2009plasma,donko2011particle,kushner2009hybrid}.
Nevertheless, multidimensional plasma simulations remain computationally
demanding, limiting their application to large-scale design
exploration~\cite{shin2022gpu,li2025fast}. To reduce the cost of repeated
simulations, data-driven surrogate models have been developed to predict
spatially resolved plasma properties~\cite{trieschmann2023machine}.
For example, Ref.~\cite{liu2024plasma_surrogate} employed deep learning
to predict the spatiotemporal evolution of plasma fields in an argon CCP.
Ref.~\cite{ahn2025sheath} used a deep operator network to predict wafer
ion flux profiles for different edge-ring geometries in an inductively
coupled plasma (ICP) reactor. Recent studies have also compared the data
efficiency of surrogate models for predicting CCP fields in fixed
geometries~\cite{zou2026ai4plasma} and across a range of electrode
gaps~\cite{yang2026ai4plasma}.

These predictive models provide a basis for solving the inverse problem
of identifying operating conditions and reactor geometries that meet
specific process requirements. Multi-objective optimization can then
be used to determine the Pareto front that characterizes the trade-off
between mean ion flux and radial nonuniformity. Although nondominated
designs can be identified from space-filling samples, promising regions
of a high-dimensional design space may remain sparsely sampled.
To focus the search on these regions, derivative-free
optimization algorithms can be coupled directly with plasma simulations.
For example, Ref.~\cite{takagi2023frequencies} combined a genetic
algorithm with a fluid model to optimize the driving frequencies of a
dual-frequency CCP for high electron density and improved uniformity.
However, waiting for costly simulations to finish at each generation
can substantially prolong the search.
Alternatively, adjoint methods can efficiently evaluate
gradients with respect to many design variables in RF discharge
models~\cite{lange2009sensitivity,lange2010design}, but require the
formulation and solution of the corresponding adjoint equations.
In contrast to these solver-based approaches, surrogate-assisted
optimization can shorten the search by replacing repeated plasma
simulations with model inference.
Kriging and radial basis function models have been used to
optimize the operating conditions of CCP
etchers~\cite{xu2014modeling,duan2014surrogate}.
Ref.~\cite{duan2014multidisciplinary} further considered the joint
optimization of operating conditions and reactor geometry using a
response surface model. More recently, Ref.~\cite{ko2023optimization}
combined a deep learning model for predicting two-dimensional plasma
fields with multi-objective particle swarm optimization to improve both
the etch rate and its uniformity in an ICP reactor. The optimized
process conditions were subsequently validated experimentally.

The effectiveness of surrogate-assisted optimization depends on three
closely related aspects, namely the generation of training data, the
construction of surrogate models and the choice of optimization
algorithms. Given the high computational cost of plasma simulations,
both the size and the distribution of the training dataset are important
for surrogate modeling. In particular, a low average prediction error
across the design space does not necessarily imply accurate predictions
in the regions favored by an optimizer. Such prediction errors can
alter the predicted Pareto front~\cite{xue2024offline}. Furthermore,
different optimization algorithms may explore different regions of the
design space, and their relative performance may change after verification
with the fluid solver. The optimization results can also be used to
guide the selection of additional training samples, potentially improving
both surrogate accuracy and optimization performance under a limited
simulation budget.

The main contributions of this work are summarized below.
\begin{enumerate}
  \item Operating conditions and reactor geometry in CCPs are jointly
  optimized using a deep ensemble of geometry-aware Fourier neural
  operator (Geo-FNO) models trained to predict wafer ion flux profiles and
  coupled plasma fields. The resulting trade-off between mean ion flux
  and uniformity is compared with that obtained by space-filling
  sampling alone.

  \item Six multi-objective optimization algorithms are systematically
  compared in terms of search efficiency and solver-verified optimization
  performance, providing practical guidance for algorithm selection
  under different process requirements.

  \item The effects of training set size and sampling strategy on
  surrogate accuracy and optimization performance are quantified.
  The data efficiency of space-filling sampling is compared with that
  of an adaptive strategy combining local sampling around designs on the
  predicted Pareto front with global sampling across the design space.
\end{enumerate}

\section{Physical Model and Dataset Generation}
\label{sec:physics}

\subsection{Reactor geometry and operating conditions}
\label{sec:configuration}

\begin{figure}[htbp]
  \centering
  \includegraphics[width=.80\linewidth]{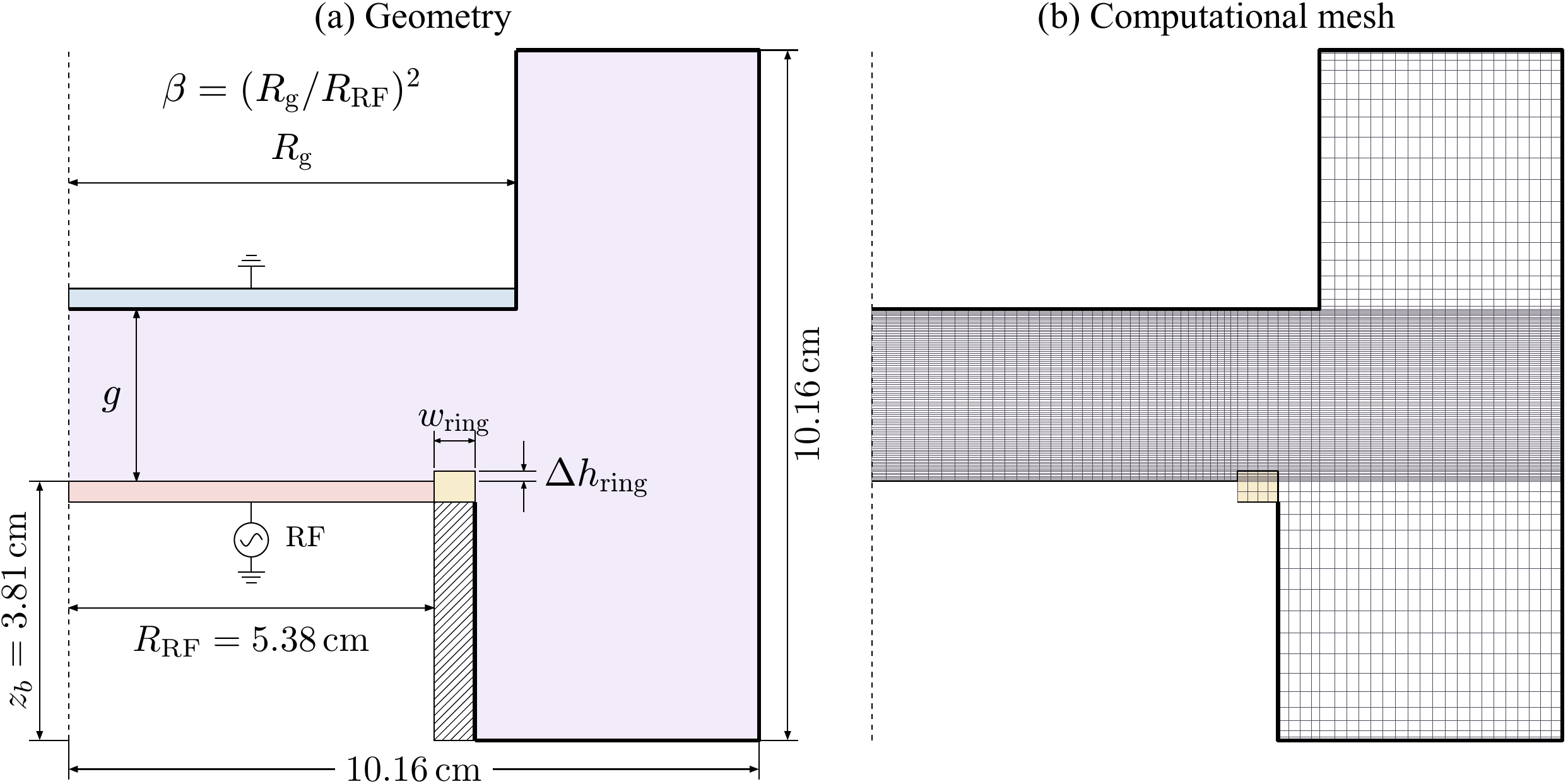}
  \caption{Axisymmetric model of the capacitively coupled plasma reactor.
  (a) Electrode gap, electrode radii and focus-ring dimensions.
  (b) Nonuniform mesh for the GEC reference cell.}
  \label{fig:reactor}
\end{figure}

To investigate the combined effects of operating conditions and reactor
geometry on the wafer ion flux, we consider a single-frequency CCP in
pure argon.
The discharge is simulated in a Gaseous Electronics Conference (GEC)
reference cell~\cite{olthoff1995gec} with an adjustable electrode gap,
a variable upper-to-lower electrode area ratio, and a dielectric focus
ring of variable width and height. Figure~\ref{fig:reactor} shows the
two-dimensional axisymmetric model of the reactor. The cylindrical chamber
has a radius and height of 10.16~cm and contains two parallel circular
electrodes. The wafer covers the lower electrode and is surrounded by
the focus ring.

The design space for process optimization and reactor design comprises
three operating parameters and four geometric parameters, with ranges
given in Table~\ref{tab:domain}.
\begin{itemize}
  \item \textbf{Operating parameters}\enspace
  The argon pressure $p$, radio-frequency (RF) voltage amplitude
  $V_{\mathrm{RF}}$ and driving frequency $f_{\mathrm{RF}}$ specify the
  operating conditions. The lower electrode is driven by a sinusoidal
  voltage with period $T=1/f_{\mathrm{RF}}$, while the upper electrode,
  chamber walls and ring support are grounded. The potentials of the
  powered and grounded electrodes are
  \begin{equation}
    \phi_{\mathrm{RF}}(t)=V_{\mathrm{RF}}\sin(2\pi f_{\mathrm{RF}}t),\qquad
    \phi_g(t)=0.
    \label{eq:drive}
  \end{equation}
  \item \textbf{Electrode geometry}\enspace
  The two design variables are the electrode gap $g$ and the upper-to-lower
  electrode area ratio $\beta$.
  The wafer radius and height above the chamber floor are fixed at
  $R_{\mathrm{RF}}=5.38$~cm and $z_b=3.81$~cm, respectively.
  The upper electrode is therefore located at $z_t=z_b+g$ and has a
  radius of $R_g=R_{\mathrm{RF}}\sqrt{\beta}$.
  \item \textbf{Focus-ring geometry}\enspace
  The focus-ring geometry is specified by its radial width
  $w_{\mathrm{ring}}$ and height offset $\Delta h_{\mathrm{ring}}$
  relative to the wafer surface. The dielectric ring ($\varepsilon_r=4$)
  extends from $r=R_{\mathrm{RF}}$ to $r=R_{\mathrm{RF}}+w_{\mathrm{ring}}$.
  Its base lies 0.30~cm below the wafer surface and its top lies at
  $z=z_b+\Delta h_{\mathrm{ring}}$.
\end{itemize}

\begin{table}[htbp]
  \centering\small
  \caption{Design variables and their ranges for data generation and optimization.}
  \label{tab:domain}
  \begin{tabular}{@{}llcl@{}}
    \toprule
    Variable & Symbol & Range & Unit \\
    \midrule
    RF voltage amplitude & $V_{\mathrm{RF}}$ & $[100, 200]$ & V \\
    Driving frequency & $f_{\mathrm{RF}}$ & $[13.56, 54.24]$ & MHz \\
    Argon pressure & $p$ & $[0.10, 1.00]$ & Torr \\
    Electrode gap & $g$ & $[2.54, 5.08]$ & cm \\
    Upper-to-lower electrode area ratio & $\beta$ & $[0.50, 1.50]$ & -- \\
    Focus-ring width & $w_{\mathrm{ring}}$ & $[0.15, 0.60]$ & cm \\
    Focus-ring height relative to the wafer & $\Delta h_{\mathrm{ring}}$ & $[-0.15, 0.15]$ & cm \\
    \bottomrule
  \end{tabular}
\end{table}

\subsection{Plasma fluid model and numerical discretization}
\label{sec:fluid}

The drift--diffusion model describes electrons and singly charged argon
ions in a stationary, uniform background of neutral argon at $T_g=300$~K
with number density $n_{\mathrm{Ar}}=p/(k_{\mathrm B}T_g)$~\cite{boeuf1995gec}.
The electron and ion number densities satisfy
\begin{align}
 \partial_t n_e+\nabla\cdot\boldsymbol{\Gamma}_e
   &= k_{\mathrm{ion}}(T_e)n_en_{\mathrm{Ar}},\qquad
 \boldsymbol{\Gamma}_e=-D_e\nabla n_e-\mu_e n_e\boldsymbol E,
 \label{eq:electron-continuity}\\
 \partial_t n_i+\nabla\cdot\boldsymbol{\Gamma}_i
   &= k_{\mathrm{ion}}(T_e)n_en_{\mathrm{Ar}},\qquad
 \boldsymbol{\Gamma}_i=-D_i\nabla n_i+\mu_i n_i\boldsymbol E,
 \label{eq:ion-continuity}
\end{align}
where $\boldsymbol E=-\nabla\phi$ is the electric field and
$\boldsymbol{\Gamma}_s$, $D_s$ and $\mu_s$ denote the particle flux,
diffusion coefficient and mobility of species $s\in\{e,i\}$, respectively.
The common source term accounts for electron--ion pair production by
electron-impact ionization. The electron energy density
$\mathcal E_e=\tfrac32 n_e k_{\mathrm B}T_e$ satisfies
\begin{equation}
 \partial_t\mathcal E_e+\nabla\cdot\boldsymbol q_e
 =-e\boldsymbol{\Gamma}_e\cdot\boldsymbol E-Q_{\mathrm{coll}},\qquad
 \boldsymbol q_e=\tfrac52 k_{\mathrm B}
 (T_e\boldsymbol{\Gamma}_e-D_e n_e\nabla T_e),
 \label{eq:energy}
\end{equation}
where $\boldsymbol q_e$ is the electron energy flux and $e$ is the
elementary charge. The energy loss due to ionization, excitation and
elastic collisions is
\begin{equation}
 Q_{\mathrm{coll}}=n_e\left[
 n_{\mathrm{Ar}}\big(k_{\mathrm{ion}}\Delta\varepsilon_{\mathrm{ion}}
 +k_{\mathrm{ex}}\Delta\varepsilon_{\mathrm{ex}}\big)
 +\nu_m\,\frac{3m_e}{m_{\mathrm{Ar}}}k_{\mathrm B}(T_e-T_g)\right],
 \label{eq:collisions}
\end{equation}
where $\nu_m=e/(m_e\mu_e)$ is the electron momentum-transfer collision
frequency and $m_e$ and $m_{\mathrm{Ar}}$ are the electron and argon
atom masses, respectively.
The ionization and excitation losses are 15.68 and 11.56~eV per event,
respectively. Excitation enters only the energy balance. The electron
transport and reaction coefficients are tabulated against $T_e$ using
BOLSIG+~\cite{hagelaar2005bolsig} and the Phelps argon cross sections.
Ion transport coefficients are tabulated against
$|\boldsymbol E|/n_{\mathrm{Ar}}$~\cite{ellis1976transport,basurto2000mobility}.

The surface charge density $\sigma_s$ on the focus ring evolves according to
\begin{equation}
 \partial_t\sigma_s
 =e(\boldsymbol{\Gamma}_i-\boldsymbol{\Gamma}_e)\cdot\boldsymbol n,
 \label{eq:charging}
\end{equation}
where $\boldsymbol n$ is the outward unit normal to the plasma domain.
The electrostatic potential in the plasma and the ring is obtained from
Poisson's equation,
\begin{equation}
 -\nabla\cdot(\varepsilon\nabla\phi)=
 \begin{cases}
 e(n_i-n_e), & \text{in the plasma},\\
 0, & \text{in the ring},
 \end{cases}
 \qquad
 \varepsilon=
 \begin{cases}
 \varepsilon_0, & \text{in the plasma},\\
 \varepsilon_r\varepsilon_0, & \text{in the ring}.
 \end{cases}
 \label{eq:poisson}
\end{equation}
Across the plasma--ring interface, $\phi$ is continuous and the electric field satisfies
\begin{equation}
  \varepsilon_0\boldsymbol n\cdot
  \bigl(\varepsilon_r\boldsymbol E_{\mathrm{ring}}-\boldsymbol E_{\mathrm{plasma}}\bigr)
  =\sigma_s .
  \label{eq:ring-interface}
\end{equation}
Solid surfaces absorb charged particles without secondary
electron emission~\cite{sakiyama2007nonthermal},
\begin{equation}
 \boldsymbol{\Gamma}_e\cdot\boldsymbol n
 =\frac{n_e}{4}\sqrt{\frac{8k_{\mathrm B}T_e}{\pi m_e}},\qquad
 \boldsymbol{\Gamma}_i\cdot\boldsymbol n
 =\max(\mu_i n_i\boldsymbol E\cdot\boldsymbol n,0),\qquad
 \boldsymbol q_e\cdot\boldsymbol n
 =\tfrac52 k_{\mathrm B}T_e\,\boldsymbol{\Gamma}_e\cdot\boldsymbol n .
 \label{eq:wall}
\end{equation}
The symmetry axis at $r=0$ has zero normal electric field and zero normal fluxes.

The governing equations are discretized as described in Refs.~\cite{zou2026ai4plasma,yang2026ai4plasma}.
The cell-centered finite-volume method uses an axisymmetric mesh fitted to
the material interfaces and refined near the electrodes (Fig.~\ref{fig:reactor}(b)).
Drift and diffusion fluxes are evaluated by first-order upwinding and
central differences, respectively. The transport equations are advanced
in time using the backward Euler scheme. A semi-implicit Poisson
solver~\cite{lin2012semiimplicit} provides the electric field for transport.
At the ring surface, $\sigma_s$ is updated from the normal ion and electron
fluxes according to Eq.~\eqref{eq:charging}.

\subsection{Wafer ion flux and its dependence on operating and geometric parameters}
\label{sec:wafer}

In plasma processing, the ion flux incident on the wafer is of primary
interest because it quantifies the local rate of ion bombardment.
Its radial profile $\Gamma_i(r)$ is defined by averaging the
normal component of the ion flux over the last complete RF cycle,
\begin{equation}
 \Gamma_i(r)=\frac{1}{T}\int_{t_f-T}^{t_f}
 \boldsymbol{\Gamma}_i(r,z_b,t)\cdot\boldsymbol n\,\mathrm{d}t ,
 \label{eq:waferflux}
\end{equation}
where $t_f$ denotes the end of the cycle. The mean ion flux
$\bar\Gamma_i$ and its nonuniformity $\NU$ are defined as the
area-weighted mean and coefficient of variation of this profile over
the entire wafer, respectively,
\begin{equation}
 \bar\Gamma_i=\frac{2}{R_{\mathrm{RF}}^2}
 \int_0^{R_{\mathrm{RF}}}\Gamma_i(r)\,r\,\mathrm{d}r,\qquad
 \NU=\frac{1}{\bar\Gamma_i}
 \sqrt{\frac{2}{R_{\mathrm{RF}}^2}\int_0^{R_{\mathrm{RF}}}
 (\Gamma_i(r)-\bar\Gamma_i)^2\,r\,\mathrm{d}r}.
 \label{eq:wafermetrics}
\end{equation}
The mean flux $\bar\Gamma_i$ is reported in units of $\fluxunit$ and $\NU$ as a percentage.

\begin{figure}[H]
  \centering
  \includegraphics[width=.92\linewidth,trim=0 22 0 4,clip]{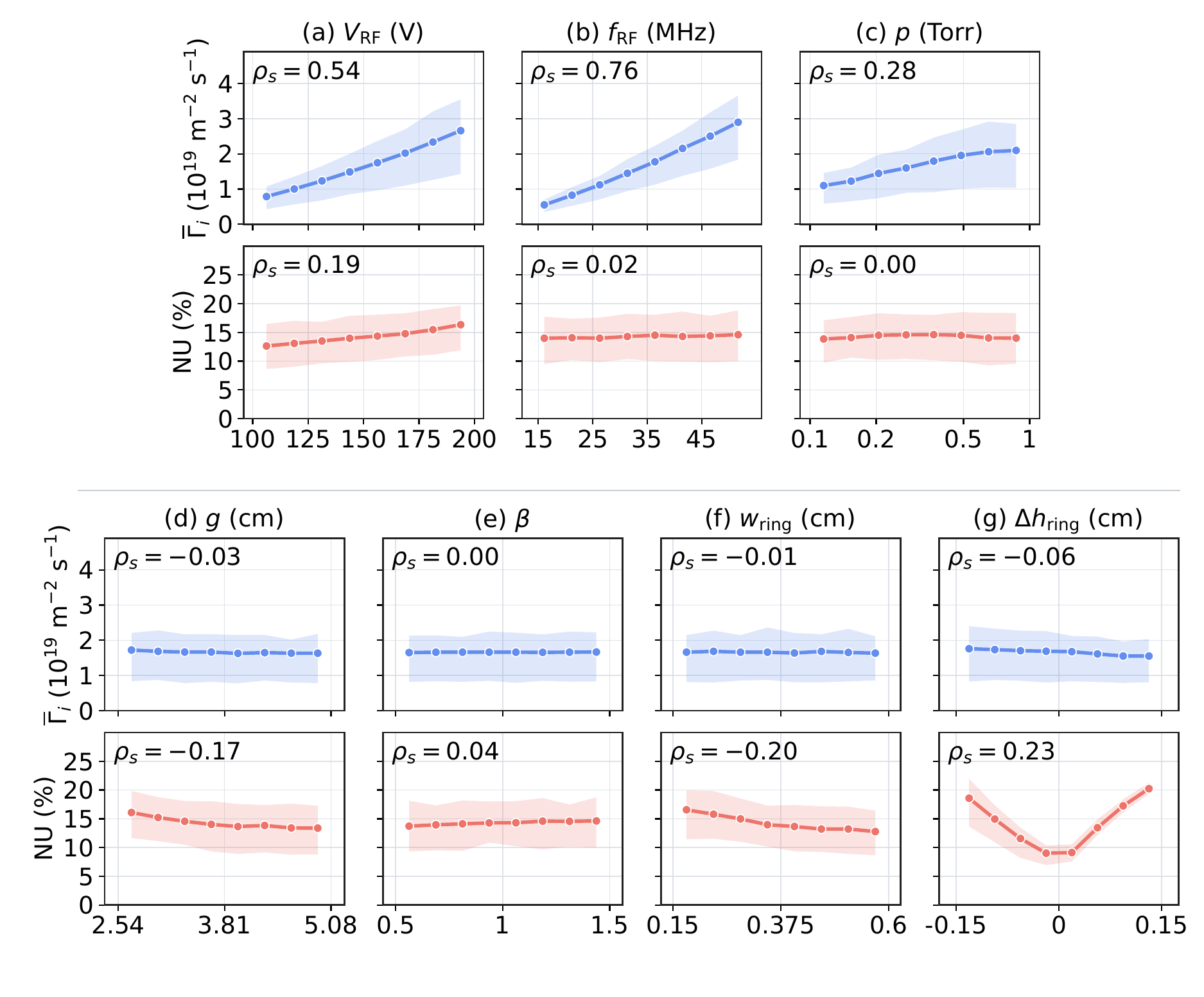}
  \caption{Mean ion flux and nonuniformity as functions of the operating and
  geometric parameters. Points and shading show the mean and interquartile
  range within each equal-count bin. Spearman's rank correlation coefficient
  $\rho_s$ is calculated from the individual simulations.}
  \label{fig:wafer-trends}
\end{figure}

\textbf{Trends across the design space.}\enspace
Figure~\ref{fig:wafer-trends} summarizes 1,024 fluid simulations in which the seven
parameters were sampled jointly using a Sobol sequence over the ranges in
Table~\ref{tab:domain}. The mean ion flux $\bar\Gamma_i$ is positively correlated with all three
operating parameters. The correlation is strongest for the driving frequency
$f_{\mathrm{RF}}$ ($\rho_s=0.76$), followed by the RF voltage amplitude
$V_{\mathrm{RF}}$ ($\rho_s=0.54$) and argon pressure $p$ ($\rho_s=0.28$).
The marginal correlations between the mean ion flux and
the geometric parameters are weak.
Geometric trends are more pronounced in $\NU$, particularly for the
focus-ring height. The average $\NU$ is lowest when the ring is nearly
flush with the wafer and increases as the ring surface moves above or
below the wafer plane.

\begin{figure}[htbp]
  \centering
  \includegraphics[width=.92\linewidth]{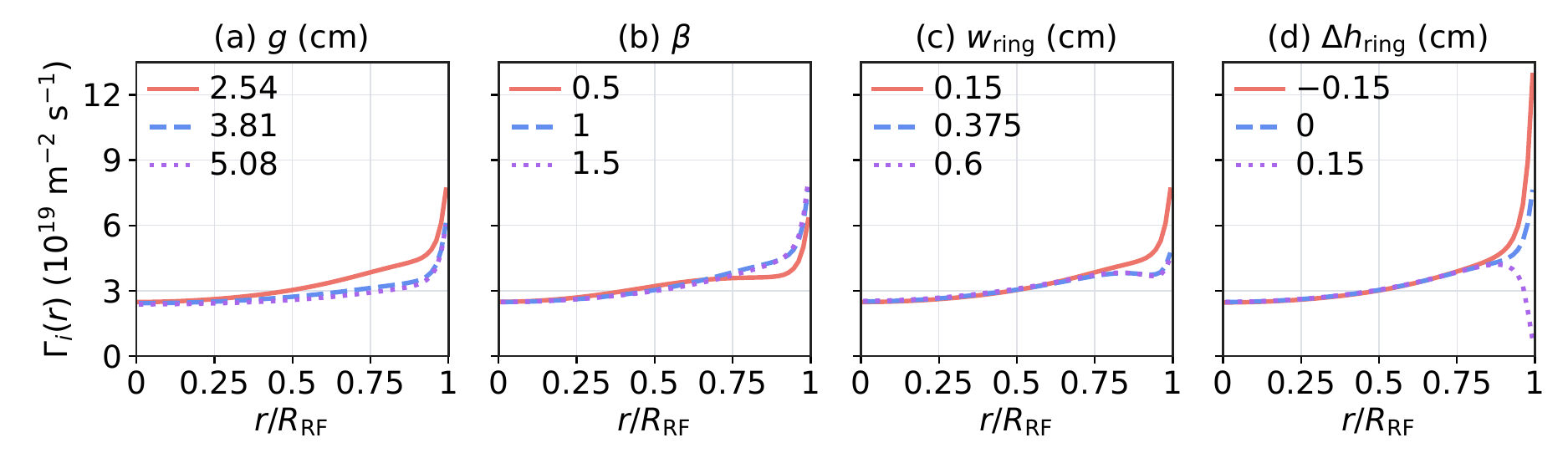}
  \caption{Radial ion flux profiles at 0.10~Torr, 200~V and 54.24~MHz
  for different (a)~electrode gaps, (b)~electrode area ratios,
  (c)~focus-ring widths and (d)~focus-ring heights. The corresponding
  ion density distributions are shown in Fig.~\ref{fig:wafer-density}
  in Appendix~\ref{app:wafer-density}.}
  \label{fig:wafer-profiles}
\end{figure}

\begin{figure}[htbp]
  \centering
  \includegraphics[width=.92\linewidth]{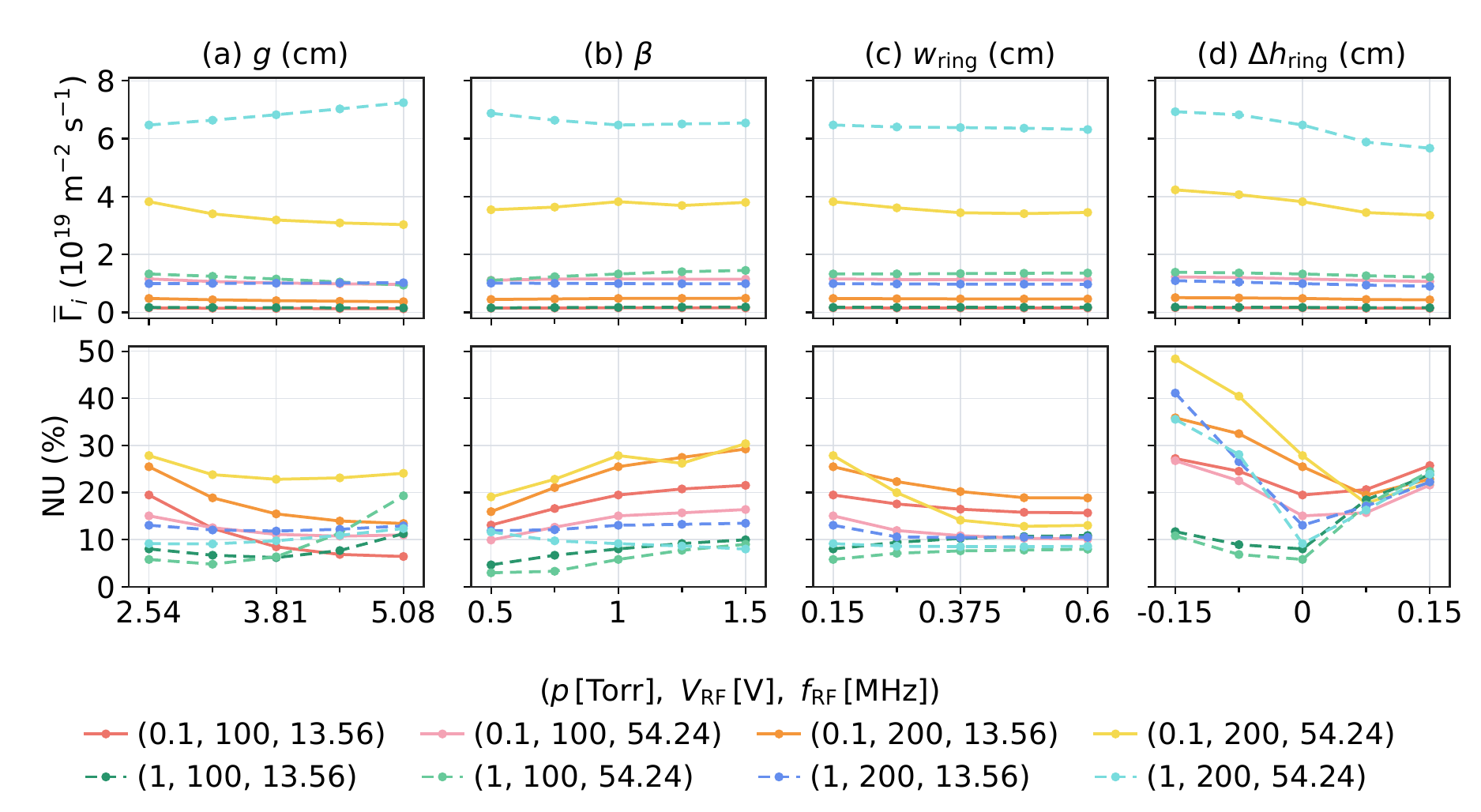}
  \caption{Mean ion flux (top) and nonuniformity (bottom) as functions
  of (a)~electrode gap, (b)~electrode area ratio, (c)~focus-ring width
  and (d)~focus-ring height under eight operating conditions.}
  \label{fig:wafer-geometry}
\end{figure}

\textbf{Effects of reactor geometry.}\enspace
Figure~\ref{fig:wafer-profiles} shows how the radial ion flux profile
changes as each geometric parameter is varied in turn from a baseline
configuration with $g=2.54$~cm, $\beta=1$, $w_{\mathrm{ring}}=0.15$~cm
and $\Delta h_{\mathrm{ring}}=0$. At 0.10~Torr, 200~V and 54.24~MHz,
the largest changes in all four sweeps occur near the wafer edge,
particularly when the focus-ring height is varied.
Figure~\ref{fig:wafer-geometry} compares $\bar\Gamma_i$ and $\NU$ at
the eight combinations of the lower and upper bounds of $p$,
$V_{\mathrm{RF}}$ and $f_{\mathrm{RF}}$. The effects of electrode geometry
depend strongly on the operating conditions. For example, at 200~V and
54.24~MHz, increasing $g$ reduces $\bar\Gamma_i$ at 0.10~Torr but increases
it at 1~Torr. A similar reversal is observed in the dependence of $\NU$ on
$\beta$. The ring width has a relatively small influence on $\bar\Gamma_i$,
although its effect on $\NU$ varies considerably with the operating
conditions. Increasing the ring height consistently reduces $\bar\Gamma_i$
across all eight conditions, while $\NU$ exhibits a nonmonotonic dependence,
reaching a minimum when the ring is flush with or slightly above the wafer
surface. These observations help explain the weak overall correlations in
Fig.~\ref{fig:wafer-trends} and highlight the importance of jointly
optimizing the operating and geometric parameters.

\section{Surrogate Modeling and Multi-Objective Optimization}
\label{sec:methods}

\begin{figure}[H]
  \centering
  \includegraphics[width=\linewidth,trim=0 14 0 9,clip]{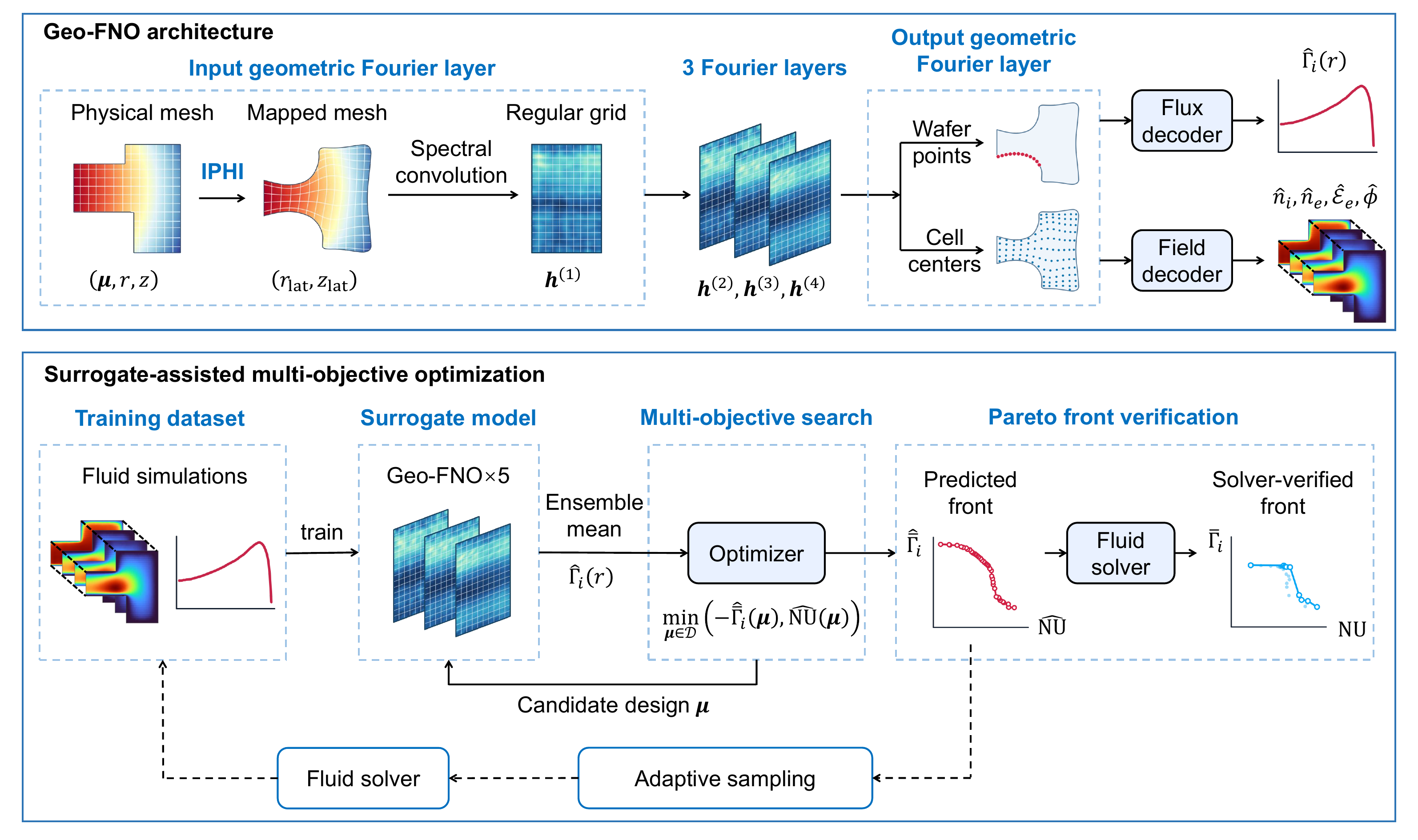}
  \caption{Geo-FNO architecture (top) and surrogate-assisted optimization (bottom).}
  \label{fig:geofno-workflow}
\end{figure}

As shown in Section~\ref{sec:wafer}, the influence of reactor geometry on
the wafer ion flux depends on the operating conditions. We therefore
consider the joint optimization of operating and geometric parameters
to maximize the mean ion flux and minimize its radial nonuniformity.
However, coupling an optimizer directly to the fluid solver requires
new fluid simulations at each iteration, making the overall optimization
process potentially too time-consuming for routine engineering applications.
To reduce the optimization time, we adopt the surrogate-assisted
multi-objective optimization framework illustrated in
Fig.~\ref{fig:geofno-workflow}. A surrogate model trained on fluid
simulation data predicts the radial ion flux profile, from which both
objectives are evaluated during the search. Selected designs along the
predicted Pareto front are subsequently verified using the fluid solver.
The following subsections describe the surrogate modeling procedure
(Section~\ref{sec:geofno}), the multi-objective optimization algorithms
(Section~\ref{sec:search_protocol}), and the performance metrics used to
evaluate the optimization results (Section~\ref{sec:selection}).

\subsection{Geo-FNO surrogate modeling}
\label{sec:geofno}

\textbf{Dataset preparation.}\enspace
To assess how training set size affects prediction accuracy, a
geometry-aware Fourier neural operator (Geo-FNO) is trained on five
nested subsets of the 1,024 fluid simulations summarized in
Fig.~\ref{fig:wafer-trends}. Each training set contains the first
$N_{\mathrm{train}}$ cases in the Sobol sequence, with
$N_{\mathrm{train}}\in\{64,128,256,512,1024\}$.
All models share the same validation and test sets, each generated
independently by Latin hypercube sampling of 128 additional designs.
Within the ranges in Table~\ref{tab:domain}, pressure is sampled
logarithmically and the other six parameters linearly.
The design vector in this study is
\begin{equation}
 \boldsymbol\mu=\big(V_{\mathrm{RF}},f_{\mathrm{RF}},
 \log_{10}p,g,\beta,w_{\mathrm{ring}},
 \Delta h_{\mathrm{ring}}\big).
 \label{eq:design}
\end{equation}

Although the optimization objectives in this study are derived from
the radial ion flux profile at the wafer, spatially resolved plasma
fields are also valuable for industrial process diagnostics. For
example, changes in ion density and electrostatic potential near the
focus ring can help explain variations in ion flux at the wafer edge.
The surrogate model therefore predicts the wafer ion flux profile
together with four cycle-averaged plasma fields. The corresponding
training targets at radial position $r_k$ on the wafer and at the
center of cell $j$ are
\begin{equation}
 y_{\Gamma,k}=\log_{10}\Gamma_i(r_k),
 \qquad \boldsymbol Q_j=
 \big(\log_{10}\mathcal E_e,\log_{10}n_i,\log_{10}n_e,\phi\big)_j,
 \label{eq:outputs}
\end{equation}
where the logarithms use numerical values in SI units. Each design
variable and output channel is standardized using its mean and standard
deviation over the corresponding training set.

\begingroup
\setlength{\abovedisplayskip}{5pt plus 1pt minus 2pt}
\setlength{\belowdisplayskip}{\abovedisplayskip}
\setlength{\parskip}{1.5pt}
\textbf{Surrogate architecture.}\enspace
The results in Refs.~\cite{zou2026ai4plasma,yang2026ai4plasma} suggest
that Fourier neural operators can offer advantages in data efficiency
for CCP field prediction. The present study therefore adopts
Geo-FNO~\cite{li2023geofno} with a learned coordinate mapping to
accommodate variations in electrode and focus-ring geometry.

As shown in Fig.~\ref{fig:geofno-workflow}, Geo-FNO takes the standardized design vector $\widetilde{\boldsymbol\mu}$
and the physical coordinates $(r,z)$ of the cell centers and wafer
sampling points as inputs. To accommodate different solver meshes,
the inverse-mapping network (IPHI) maps the physical coordinates to
latent coordinates according to
\begin{equation}
 (r_{\mathrm{lat}},z_{\mathrm{lat}})
 =\mathcal M(r,z,\widetilde{\boldsymbol\mu}_{\mathrm{geom}};\theta),
 \label{eq:deformation}
\end{equation}
where $\widetilde{\boldsymbol\mu}_{\mathrm{geom}}$ contains the four
geometric parameters in $\widetilde{\boldsymbol\mu}$ and $\theta$
denotes the trainable parameters of the mapping network. 
A linear layer encodes the design vector and the coordinates of each
cell center. Using Eq.~\eqref{eq:deformation}, the first geometric Fourier
layer maps these features to a field $\boldsymbol h^{(1)}$ on a regular
latent grid. Three Fourier layers then update this field as
\begin{equation}
 \boldsymbol h^{(\ell+1)} =
 \operatorname{GELU}\!\left[
 \mathcal F^{-1}\!\left(
 \boldsymbol R^{(\ell)}\mathcal F\boldsymbol h^{(\ell)}\right)
 +\boldsymbol W^{(\ell)}\boldsymbol h^{(\ell)}
 +\boldsymbol b^{(\ell)}\right],
 \qquad \ell=1,2,3,
 \label{eq:fourier-layer}
\end{equation}
where $\mathcal F$ denotes the Fourier transform and $\mathcal F^{-1}$ its
inverse. The layer learns the spectral weights $\boldsymbol R^{(\ell)}$,
the pointwise channel transformation $\boldsymbol W^{(\ell)}$ and the
position-dependent bias $\boldsymbol b^{(\ell)}$.

The final geometric Fourier layer evaluates the features at the wafer
sampling points and cell centers for the flux and field decoders,
respectively. The flux decoder also receives a linear projection of
the coordinates and design variables.
Table~\ref{tab:network} in Appendix~\ref{app:settings} lists the network
architecture and the settings used for training with AdamW~\cite{loshchilov2019adamw}.

\textbf{Deep ensemble.}\enspace
Even when trained on the same dataset, neural networks with different
random initializations can yield different predictions. To reduce the
sensitivity of the optimization results to these variations, we adopt
a deep ensemble~\cite{lakshminarayanan2017deep} of five Geo-FNO models
trained independently with different random seeds. For each candidate
design, the five predicted ion flux profiles are averaged pointwise in
physical units. Both optimization objectives are then evaluated from
the ensemble-averaged profile using Eq.~\eqref{eq:wafermetrics}.

\textbf{Training protocol and loss function.}\enspace
Training minimizes the average of the following loss over all training cases,
\begin{equation}
 \mathcal L=\mathcal L_{\mathrm{field}}+\mathcal L_{\mathrm{flux}} .
 \label{eq:loss}
\end{equation}
Both terms use physical quantities recovered by reversing the
standardization and logarithmic transformations. The field loss averages
the squared relative $L_2$ errors of the four fields,
\begin{equation}
 \mathcal L_{\mathrm{field}}=
 \frac14\sum_{q\in\{\mathcal E_e,n_i,n_e,\phi\}}
 \frac{\sum_j V_j(\widehat q_j-q_j)^2}{\sum_j V_jq_j^2},
 \label{eq:fieldloss}
\end{equation}
where $V_j=\pi(r_{j+1}^2-r_j^2)\,\Delta z_j$ is the volume of cell $j$,
which spans the radial interval $[r_j,r_{j+1}]$ and has axial width
$\Delta z_j$. Hats denote
predictions. The flux loss gives equal weight to errors in the radial
profile and in each of the two optimization objectives,
\begin{equation}
 \mathcal L_{\mathrm{flux}}=\frac13\left[
 \frac{\int_0^{R_{\mathrm{RF}}}
  (\widehat\Gamma_i(r)-\Gamma_i(r))^2r\,\mathrm{d}r}
  {\int_0^{R_{\mathrm{RF}}}\Gamma_i^2(r)\,r\,\mathrm{d}r}
 +\left(\frac{\widehat{\bar\Gamma}_i-\bar\Gamma_i}
 {\bar\Gamma_i}\right)^2
 +\frac{(\widehat{\NU}-\NU)^2}{\NU^2+0.01^2}\right].
 \label{eq:fluxloss}
\end{equation}
Here $\NU$ is a fraction, and $0.01^2$ limits the weight of nearly uniform profiles.
\par\endgroup

\textbf{Prediction accuracy.}\enspace
Table~\ref{tab:surrogate-accuracy} compares Geo-FNO prediction errors
across training set sizes using the same test cases. For each case,
the relative error in the ion flux profile is
$\|\widehat{\Gamma}_i-\Gamma_i\|_p/\|\Gamma_i\|_p$ for $p=1,2,\infty$.
The $L_1$ and $L_2$ norms are area-weighted. The relative $L_\infty$
error is the largest absolute deviation divided by the peak simulated flux.

\begin{table}[htbp]
 \centering\small
 \caption{Test errors for the ion flux profile and the two
 optimization objectives (mean~$\pm$~standard deviation across five models). The last
 two columns give the mean absolute relative error in $\bar\Gamma_i$ (\%)
 and the mean absolute error in $\NU$ (percentage points, pp).}
 \label{tab:surrogate-accuracy}
 \setlength{\tabcolsep}{3pt}
 \begin{tabular*}{0.96\linewidth}{@{\extracolsep{\fill}}rccccc@{}}
 \toprule
 \multirow{2}{*}{$N_{\mathrm{train}}$} &
 \multicolumn{3}{c}{Ion flux profile (\%)} &
 \multicolumn{2}{c@{}}{Objectives} \\
 \cmidrule(lr){2-4}\cmidrule(l){5-6}
 & $L_1$ & $L_2$ & $L_\infty$
 & $\bar\Gamma_i$ (\%) & $\NU$ (pp) \\
 \midrule
 64 & $10.12\pm0.42$ & $10.97\pm0.36$ & $15.83\pm1.16$ & $9.56\pm0.48$ & $1.91\pm0.16$ \\
 128 & $5.63\pm0.44$ & $6.15\pm0.45$ & $9.36\pm0.69$ & $5.38\pm0.44$ & $1.14\pm0.03$ \\
 256 & $3.37\pm0.07$ & $3.77\pm0.08$ & $6.13\pm0.13$ & $3.14\pm0.07$ & $0.84\pm0.04$ \\
 512 & $2.43\pm0.07$ & $2.80\pm0.07$ & $4.86\pm0.17$ & $2.22\pm0.06$ & $0.65\pm0.04$ \\
 1,024 & $1.71\pm0.04$ & $2.04\pm0.04$ & $3.85\pm0.10$ & $1.51\pm0.04$ & $0.57\pm0.02$ \\
 \bottomrule
 \end{tabular*}
\end{table}

\begin{figure}[htbp]
  \centering
  \includegraphics[width=\linewidth]{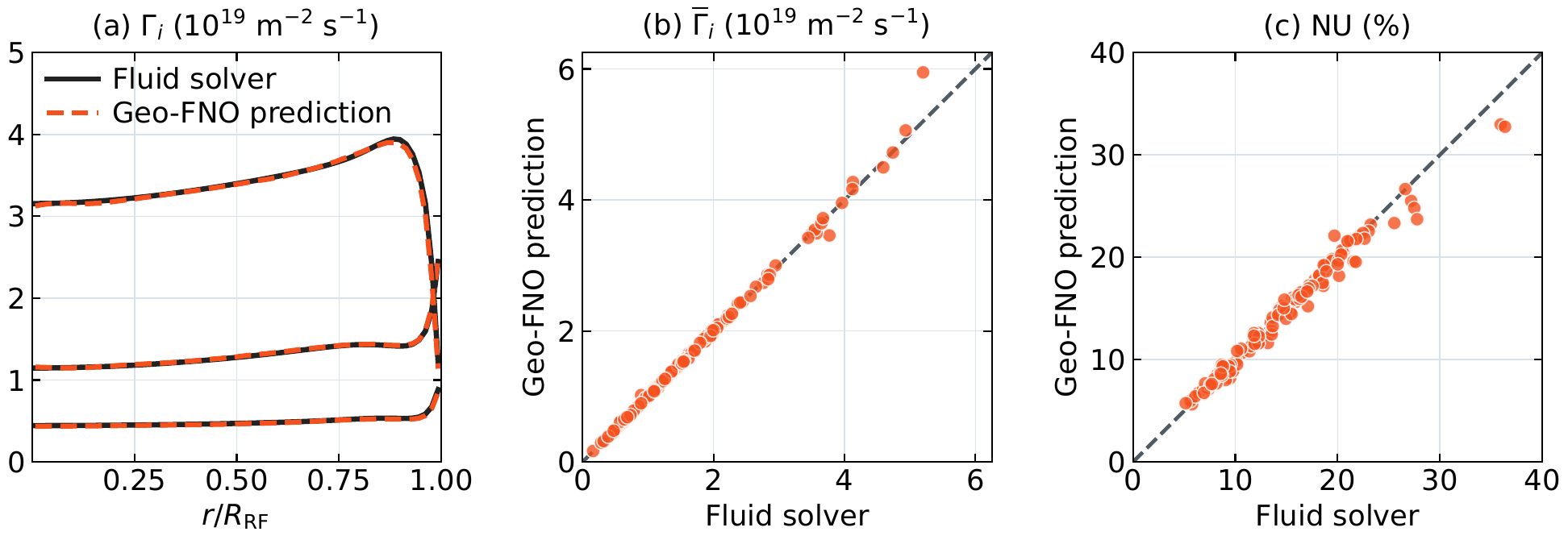}
  \caption{Test-set predictions from an ensemble of five Geo-FNO models
  ($N_{\mathrm{train}}=1{,}024$).
  (a) Radial profiles for the cases closest to the 10th, 50th and 90th
  percentiles of the simulated mean ion flux.
  (b) Mean ion flux and (c) nonuniformity for all test cases.
  The dashed diagonals indicate exact agreement.}
  \label{fig:surrogate-accuracy}
\end{figure}

As $N_{\mathrm{train}}$ increases from 64 to 1,024, the volume-weighted
relative $L_2$ error averaged over the four plasma fields decreases
from 10.34\% to 2.04\%, while the mean relative $L_2$ error in the
wafer ion flux profile falls from 10.97\% to 2.04\%.
Figure~\ref{fig:surrogate-accuracy}(a) compares the predicted and simulated
radial profiles for the three test cases closest to the 10th, 50th and
90th percentiles of the simulated mean ion flux.
Geo-FNO reproduces the shape of all three profiles, including the sharp
drop near the wafer edge in the high-flux case.
Figure~\ref{fig:surrogate-accuracy}(b) plots the predicted mean ion flux
against the simulated value for each test case, and
Fig.~\ref{fig:surrogate-accuracy}(c) shows the same comparison for $\NU$.
Predictions for both objectives lie close to the diagonal over the
tested range ($\NU\geq 5.15\%$), with slightly more scatter in $\NU$.

\subsection{Multi-objective optimization}
\label{sec:search_protocol}

\textbf{Optimization problem.}\enspace
The aim is to identify reactor designs and operating conditions that
deliver a high mean ion flux while maintaining a uniform flux across
the wafer. With both objectives written in minimization form, the
problem is
\begin{equation}
 \min_{\boldsymbol\mu\in\mathcal D}
 \big(-\bar\Gamma_i(\boldsymbol\mu),\,\NU(\boldsymbol\mu)\big),
 \label{eq:objectives}
\end{equation}
where $\mathcal D$ is the seven-dimensional design space in
Table~\ref{tab:domain}. A design dominates another if it provides at
least as much mean flux with no greater nonuniformity and improves
at least one of the two objectives. The objective values of all
nondominated designs in $\mathcal D$ form the Pareto front.

During optimization, both objectives are evaluated from the
ensemble-averaged ion flux profile using Eq.~\eqref{eq:wafermetrics}.
The surrogate model remains fixed throughout the search, without
further interaction with the fluid solver. Six multi-objective
optimization algorithms are compared in this study.

\textbf{Pareto-based evolutionary algorithms.}\enspace
The nondominated sorting genetic algorithm~II (NSGA-II)~\cite{deb2002nsga}
generates offspring through crossover and mutation. The next generation
is selected from the combined parent and offspring populations by Pareto
rank, with larger crowding distances favored to maintain diversity
within each front.

Nondominated sorting differential evolution (NSDE)~\cite{storn1997de,deb2002nsga}
uses the same rule to select survivors. Its differential evolution (DE)
operator forms a donor vector by adding the scaled difference between
two designs to a third,
\begin{equation}
 \boldsymbol d=\boldsymbol\mu_a+F_{\mathrm{DE}}(\boldsymbol\mu_b-\boldsymbol\mu_c),
 \label{eq:nsde-donor}
\end{equation}
where $a$, $b$ and $c$ index three distinct designs drawn at random
from the population excluding the target, and $F_{\mathrm{DE}}$ is the
scale factor. Crossover between $\boldsymbol d$ and the target yields
a trial design.

\textbf{Decomposition-based evolutionary algorithm.}\enspace
The multi-objective evolutionary algorithm based on decomposition
(MOEA/D)~\cite{zhang2007moead,li2009moead} divides the optimization
problem into scalar subproblems with different weight pairs
$(\lambda_1,\lambda_2)$.
Each subproblem minimizes the largest weighted deviation from the
best objective values found so far,
\begin{equation}
 \min_{\boldsymbol\mu\in\mathcal D}
 \max\Bigl\{
 \lambda_1\lvert f_1(\boldsymbol\mu)-f_1^{*}\rvert/\Delta f_1,\quad
 \lambda_2\lvert f_2(\boldsymbol\mu)-f_2^{*}\rvert/\Delta f_2
 \Bigr\},
 \label{eq:moead-scalar}
\end{equation}
where $f_1(\boldsymbol\mu)=-\widehat{\bar\Gamma}_i(\boldsymbol\mu)$
and $f_2(\boldsymbol\mu)=\widehat{\NU}(\boldsymbol\mu)$.
The weights $\lambda_1$ and $\lambda_2$ specify the relative importance
of maximizing the mean ion flux and minimizing NU, respectively.
The weight pairs are generated at equal intervals along the line
segment $\lambda_1+\lambda_2=1$, with $\lambda_1,\lambda_2\geq0$.
The values $f_1^{*}$ and $f_2^{*}$ are the respective minima found so far,
and $\Delta f_1$ and $\Delta f_2$ are the corresponding ranges on the
nondominated front of the baseline simulations.
Subproblems with similar weights exchange designs as the search proceeds.

\textbf{Swarm intelligence algorithms.}\enspace
In multi-objective particle swarm optimization (MOPSO),
the position $\boldsymbol{\mu}$ of each particle represents a candidate
design. Each particle is guided by its personal best position
$\boldsymbol{\mu}^{\mathrm{best}}$ and the position
$\boldsymbol{\mu}^{\mathrm{lead}}$ of a leader selected from an external
archive of nondominated designs~\cite{coello2004mopso}. The velocity
$\boldsymbol{v}$ and the new position $\boldsymbol{\mu}_{\mathrm{new}}$
are calculated as
\begin{equation}
 \begin{aligned}
  &\boldsymbol{v} \leftarrow \omega\boldsymbol{v}
   + c_1\boldsymbol{\xi}_1\odot(\boldsymbol{\mu}^{\mathrm{best}}-\boldsymbol{\mu})
   + c_2\boldsymbol{\xi}_2\odot(\boldsymbol{\mu}^{\mathrm{lead}}-\boldsymbol{\mu}),\\
  &\boldsymbol{\mu}_{\mathrm{new}} = \boldsymbol{\mu}+\boldsymbol{v},
 \end{aligned}
 \label{eq:mopso-velocity}
\end{equation}
where $\omega$ controls inertia, $c_1$ and $c_2$ weight the two search
directions, and $\odot$ denotes elementwise multiplication. The components
of $\boldsymbol{\xi}_1$ and $\boldsymbol{\xi}_2$ are drawn independently
from the uniform distribution on $[0,1]$. Each velocity component is
clipped before the position update, and the design bounds are enforced
both before and after Gaussian mutation.

The multi-objective grey wolf optimizer (MOGWO)~\cite{mirjalili2016mogwo}
selects three leaders for each individual from the archive of nondominated
designs, favoring less crowded regions of the Pareto front. Each leader
$\boldsymbol{\mu}_k^{\mathrm{lead}}$ guides the generation of a trial
position. The three trial positions are averaged to obtain the new
position,
\begin{equation}
 \begin{aligned}
  &\boldsymbol{\mu}_k^{\mathrm{trial}}
   = \boldsymbol{\mu}_k^{\mathrm{lead}}
   - \boldsymbol{A}_k \odot
   \left|\boldsymbol{C}_k \odot \boldsymbol{\mu}_k^{\mathrm{lead}}
   - \boldsymbol{\mu}\right|,\qquad k=1,2,3,\\
  &\boldsymbol{\mu}_{\mathrm{new}}
   = \frac{1}{3}\sum_{k=1}^{3}\boldsymbol{\mu}_k^{\mathrm{trial}},
 \end{aligned}
 \label{eq:mogwo-position}
\end{equation}
where the absolute value is taken componentwise. The components of
$\boldsymbol{A}_k$ and $\boldsymbol{C}_k$ are uniformly distributed on
$[-a,a]$ and $[0,2]$, respectively. The exploration coefficient $a$
decreases linearly from 2 toward 0 as the number of surrogate evaluations
increases. The design bounds are enforced after averaging.

\textbf{Direct search.}\enspace
Direct multisearch (DMS)~\cite{custodio2011dms} explores the neighborhood
of a nondominated design by varying one parameter at a time in both
directions. It combines the trial designs with the current set and
retains only nondominated designs. If no trial is retained, the step
size for the original design is halved.

\textbf{Optimization settings.}\enspace
All six algorithms are evaluated using the same Geo-FNO ensemble
($N_{\mathrm{train}}=1{,}024$). Each design variable in
Eq.~\eqref{eq:design} is scaled to $[0,1]$. Each algorithm is run with
10 random seeds, with identical initial populations of
$N_{\mathrm{pop}}=64$ designs across algorithms for each seed.
The evaluation budget is fixed at $N_{\mathrm{eval}}=2{,}606$ distinct
designs per run. The algorithm settings are summarized in
Table~\ref{tab:algorithms}. For each algorithm, the results of all runs
are combined to obtain a single predicted Pareto front, from which
$N_{\mathrm{ver}}=30$ designs are selected for verification with the
fluid solver.

\subsection{Verification and performance metrics}
\label{sec:selection}

For each selected design, the surrogate predictions are verified against
the objective values calculated from the simulated ion flux profile
using Eq.~\eqref{eq:wafermetrics}. The nondominated solutions then form
the solver-verified Pareto front. Three complementary metrics quantify the highest mean
ion flux attainable under a prescribed uniformity requirement and the
overall quality of the front.

\textbf{Maximum feasible ion flux (\boldmath$\bar\Gamma_{i,\NU\leq 5\%}$).}
For a prescribed upper limit $u$ on nonuniformity, the highest mean ion
flux among the evaluated designs satisfying $\NU\leq u$ is
\begin{equation}
 \bar\Gamma_{i,\NU\leq u}=\max_{\NU(\boldsymbol\mu)\leq u} \bar\Gamma_i(\boldsymbol\mu).
 \label{eq:fluxlimit}
\end{equation}
The main comparison uses $u=5\%$, with feasibility determined by the
simulated $\NU$.

\textbf{Hypervolume (HV).}
Equation~\eqref{eq:fluxlimit} gives the maximum feasible ion flux at a
single nonuniformity limit. Hypervolume~\cite{zitzler1999hypervolume}
extends this measure to a range of limits by integrating the positive
flux gain above $\bar\Gamma_{i,\mathrm{ref}}$ as $u$ varies from zero
to $\NU_{\mathrm{ref}}$,
\begin{equation}
  \HV=\int_0^{\NU_{\mathrm{ref}}}
  \max\{\bar\Gamma_{i,\NU\leq u}-\bar\Gamma_{i,\mathrm{ref}},\,0\}\,\mathrm{d}u.
  \label{eq:area}
\end{equation}
This integral gives the area dominated by the evaluated designs relative
to the fixed reference point
$(\bar\Gamma_{i,\mathrm{ref}},\NU_{\mathrm{ref}})=(2,10\%)$.
Here $\bar\Gamma_i$ is expressed in units of $\fluxunit$ and $u$ as a
fraction. Limits with no feasible design contribute zero area.
A larger $\HV$ indicates a greater cumulative flux gain.

\textbf{Modified inverted generational distance (IGD$^+$).}
$\IGD^{+}$~\cite{ishibuchi2015igd} measures how closely the verified
front $\mathcal V$ approaches the best-known front $\mathcal R$.
The best-known Pareto front $\mathcal R$ is constructed from all
nondominated solutions obtained from the fluid simulations performed
in this study.
In the scaled objective space $(-\bar\Gamma_i,\NU)$, the distance
from each reference point $\boldsymbol r$ to its closest verified
point $\boldsymbol v$ is averaged over the reference set,
\begin{equation}
 \IGD^{+}
 =\frac{1}{|\mathcal R|}\sum_{\boldsymbol r\in\mathcal R}
 \min_{\boldsymbol v\in\mathcal V}
 \sqrt{\max\{v_1-r_1,0\}^2+\max\{v_2-r_2,0\}^2},
 \label{eq:igd}
\end{equation}
where the subscripts 1 and 2 correspond to the scaled values of the
negative mean ion flux $-\bar\Gamma_i$ and the nonuniformity $\NU$,
respectively. The first term under the square root penalizes only a shortfall in
mean ion flux and the second only an excess in $\NU$. Each objective
is scaled by the absolute difference between its best baseline value
and its HV reference value. Smaller $\IGD^{+}$ values indicate closer
agreement with the best-known front.

\section{Results and Discussion}
\label{sec:results}

For the CCP system considered here, surrogate-assisted optimization
yields a better trade-off between mean ion flux and uniformity than
space-filling sampling alone. By replacing repeated fluid simulations
with surrogate predictions, it can also reduce the optimization time
compared with coupling the optimizer directly to the fluid solver
(Section~\ref{sec:effectiveness}). Among the six optimization algorithms
compared in Section~\ref{sec:algorithms}, NSDE is recommended for
exploring the trade-off between mean ion flux and uniformity, whereas
MOEA/D is preferred for maximizing the mean ion flux under the
prescribed nonuniformity limit of 5\%. Finally, an adaptive sampling
strategy is introduced to improve data efficiency by combining local
sampling around designs on the predicted Pareto front with global
sampling throughout the design space. With this strategy, better
optimization results can be obtained with fewer training samples
(Section~\ref{sec:data}).

\subsection{Effectiveness of surrogate-assisted optimization}
\label{sec:effectiveness}

Space-filling sampling~\cite{shang2021space} covers a wide range of
operating conditions and reactor geometries but may yield few designs
that meet the process requirements. For example, only 6 of the
1,280 designs in the training, validation and test sets satisfied
the uniformity requirement $\NU\leq5\%$. Alternatively, coupling an
optimizer directly to the fluid solver allows the search to focus on
promising regions of the design space, but each iteration requires
new fluid simulations, therefore increasing the total optimization time.
Surrogate-assisted optimization can shorten the search time by replacing
these repeated solver calls with model inference. Once trained on
existing simulation data, the surrogate predicts the radial ion flux
profile at the wafer for each candidate design. However, prediction
errors in these profiles can affect both objectives and thus alter
the Pareto front. It is therefore necessary to verify selected designs
along the predicted front using the fluid solver. The following
discussion focuses on the effectiveness of surrogate-assisted
optimization in improving the trade-off between mean ion flux and
uniformity.

\begin{figure}[htbp]
  \centering
  \includegraphics[width=.99\linewidth]{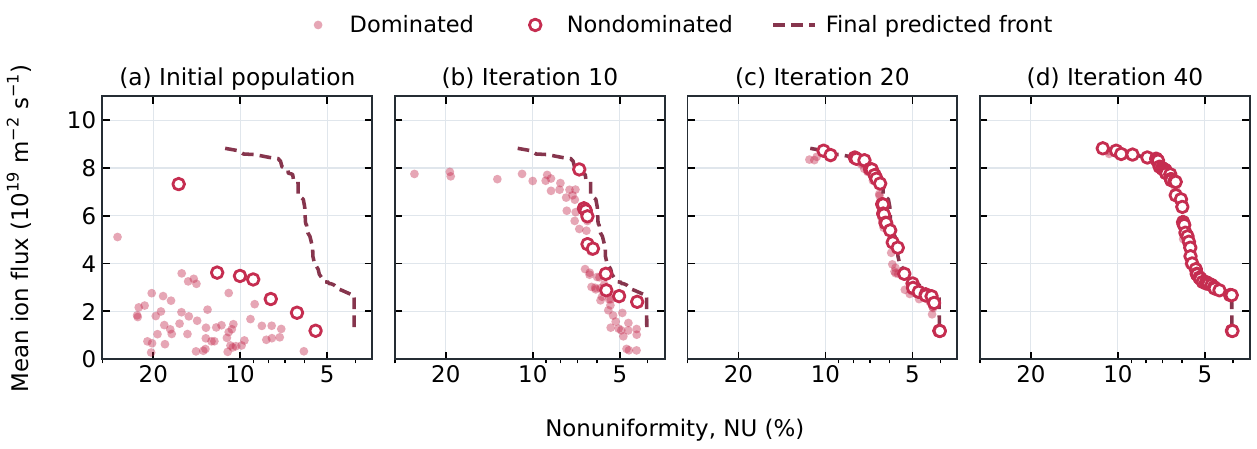}
  \caption{Evolution of the predicted Pareto front during the NSDE
  search with the Geo-FNO ensemble ($N_{\mathrm{train}}=1{,}024$).
  Panel~(a) shows the initial population. Filled dots and open circles
  represent dominated and nondominated designs, respectively.
  The dashed line shows the final predicted front.}
  \label{fig:nsde_search}
\end{figure}

\textbf{Evolution of the predicted Pareto front.}\enspace
Figure~\ref{fig:nsde_search} illustrates four stages of the
surrogate-assisted search using NSDE as an example. The designs in
the initial population are widely dispersed in objective space.
As the search progresses, the predicted Pareto front gradually advances
toward higher mean ion flux and lower nonuniformity. By iteration~20,
the overall shape of the predicted front is already close to that of
the final front.

\begin{figure}[H]
  \centering
  \includegraphics[width=.99\linewidth]{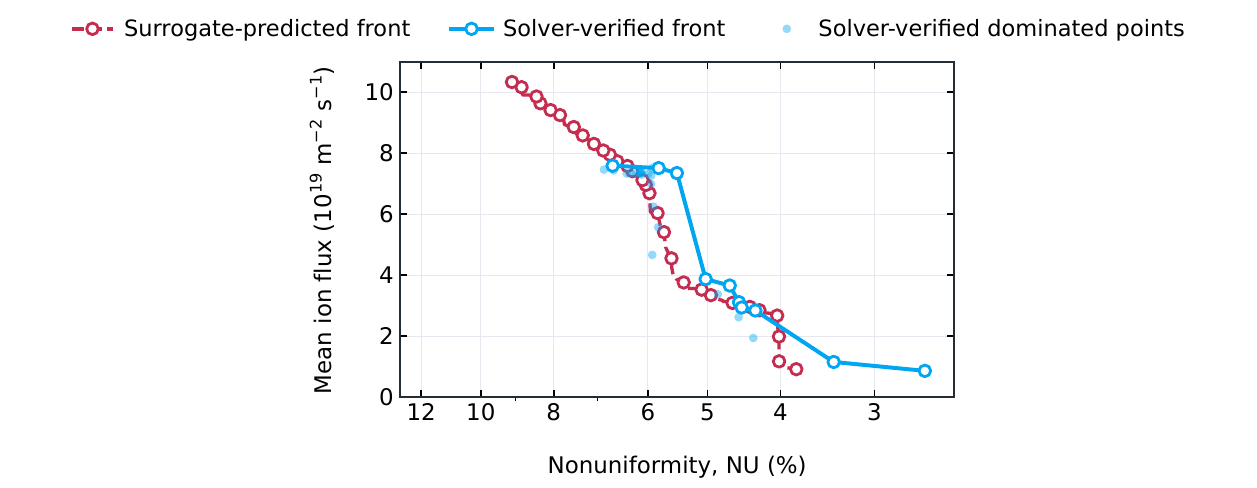}
  \caption{Comparison of the surrogate-predicted front from 10 NSDE
  runs with the solver-verified front.}
  \label{fig:verification}
\end{figure}

\textbf{Verification of the predicted Pareto front.}\enspace
To reduce the influence of the initial population, the results of
10 NSDE runs with different random seeds are combined to obtain a
single predicted Pareto front. To assess its accuracy, $N_{\mathrm{ver}}=30$
designs are selected along this front for verification with the fluid solver.
As shown in Fig.~\ref{fig:verification}, several designs
in the low-$\NU$ region exhibit lower nonuniformity than predicted.
At the high-flux end, however, the surrogate overestimates the attainable
mean ion flux. As the uniformity requirement is relaxed, the predicted
mean ion flux continues to increase, whereas the solver-verified front
levels off at $\bar{\Gamma}_i\approx7.6\times\fluxunit$.
These results suggest that the
effectiveness of surrogate-assisted optimization depends on the
prediction accuracy of the surrogate in promising regions of the
design space. This issue is further discussed in Section~\ref{sec:data}.

\begin{figure}[H]
  \centering
  \includegraphics[width=.99\linewidth]{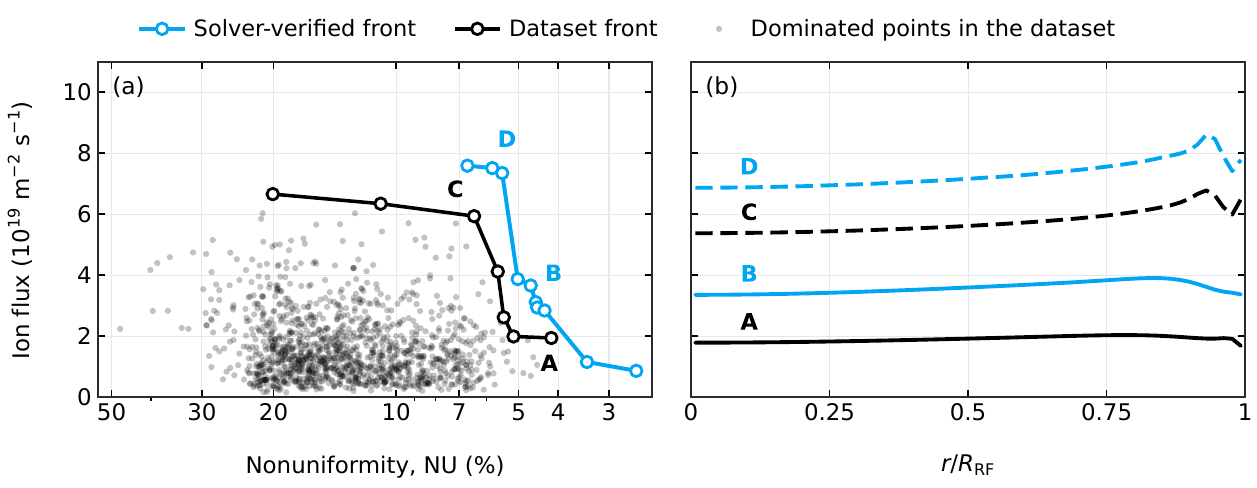}
  \caption[Comparison of the solver-verified and dataset fronts and
  radial ion flux profiles for designs A--D]{(a) Comparison of the solver-verified front after
  surrogate-assisted optimization with the dataset front.
  (b)~Radial ion flux profiles for the four designs marked A--D in (a).
  The values of $(V_{\mathrm{RF}}, f_{\mathrm{RF}}, p, g, \beta,
  w_{\mathrm{ring}}, \Delta h_{\mathrm{ring}})$ are given in the units of
  Table~\ref{tab:domain}.\\
  \textbf{A}~$(175.63, 49.27, 0.1002, 4.273, 0.514, 0.3496, +0.0231)$\hfill
  \textbf{B}~$(200.00, 54.24, 0.1607, 4.010, 0.500, 0.5899, +0.0053)$\\
  \textbf{C}~$(182.57, 53.44, 0.8240, 4.142, 1.235, 0.5645, -0.0370)$\hfill
  \textbf{D}~$(200.00, 54.20, 1.0000, 4.097, 1.221, 0.6000, -0.0315)$}
  \label{fig:sampling}
\end{figure}

\begin{table}[H]
  \centering
  \caption{Maximum feasible ion flux (in $\fluxunit$) for $\NU\leq5\%$, HV and $\IGD^{+}$
  before and after adding 30~solver-verified designs to the dataset.
  Arrows indicate whether higher ($\uparrow$) or lower ($\downarrow$)
  values are better.}
  \label{tab:allocation}
  \setlength{\tabcolsep}{5pt}
  \begin{tabular}{@{}lccrr@{}}
    \toprule
    Pareto front & Simulations & $\bar\Gamma_{i,\NU\leq5\%}\,{\uparrow}$
    & $\HV\,{\uparrow}$ & $\IGD^{+}\,{\downarrow}$ \\
    \midrule
    Dataset front & $1{,}280$ & 1.943 & 0.1586 & 0.4029 \\
    \addlinespace[2pt]
    \begin{tabular}{@{}l@{}}
      Verified front after\\
      surrogate-assisted optimization
    \end{tabular}
    & $1{,}280+30$ & \textbf{3.662}
    & \textbf{0.2686} & \textbf{0.2020} \\
    \bottomrule
  \end{tabular}
\end{table}

\textbf{Improvement over the dataset front.}\enspace
Despite the overprediction at the high-flux end, the solver-verified
front shows a clear improvement over the dataset front, as illustrated
in Fig.~\ref{fig:sampling}(a). Figure~\ref{fig:sampling}(b) compares
the radial ion flux profiles of four representative designs selected
from the two fronts. In the low-$\NU$ region, the mean ion flux
increases from 1.943 for design~A to 3.662 for design~B. In the
high-flux region, design~D achieves a 26.5\% higher mean ion flux
than design~C at a slightly lower $\NU$ (5.80\% vs.~6.43\%).
Furthermore, as summarized in Table~\ref{tab:allocation}, the maximum
feasible mean ion flux and HV increase by 88.5\% and 69.4\%,
respectively, while $\IGD^{+}$ decreases by 49.9\% relative to the
dataset front.
These improvements demonstrate the effectiveness of surrogate-assisted
optimization in identifying designs with higher mean ion flux under
different uniformity requirements.

\subsection{Comparison of multi-objective optimization algorithms}
\label{sec:algorithms}

\subsubsection{Search performance on the surrogate model}
\label{sec:surrogate_search}

\begin{figure}[htbp]
  \centering
  \includegraphics[width=.99\linewidth]{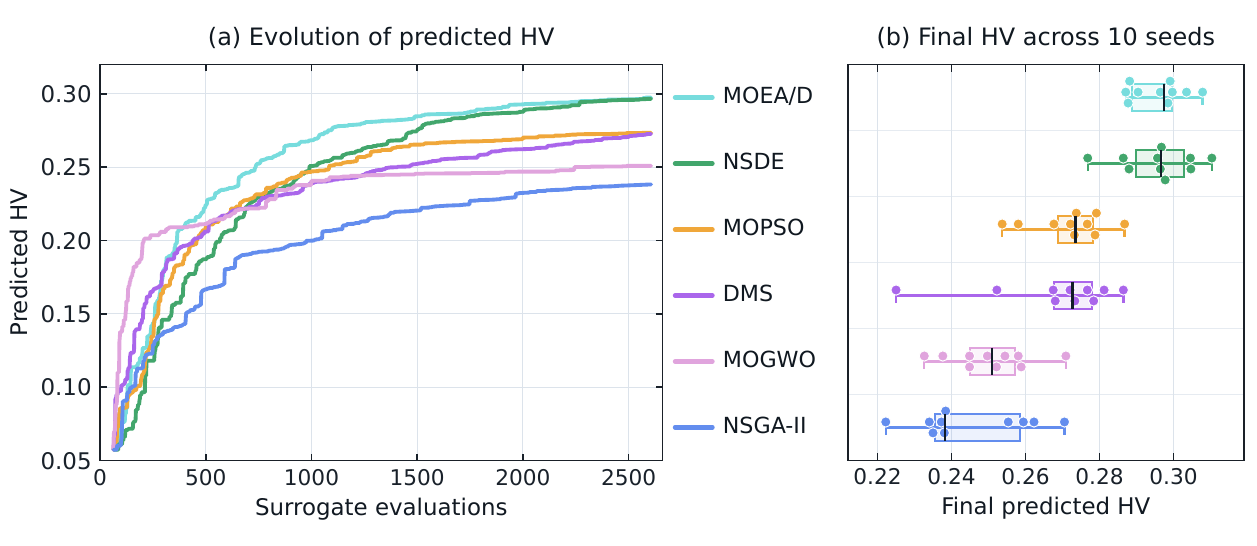}
  \caption{Search performance of the six algorithms using
  Geo-FNO ($N_{\mathrm{train}}=1{,}024$). (a)~Median predicted HV over
  10 runs versus the number of surrogate evaluations. (b)~Box plots of
  the final predicted HV across the 10 runs for each algorithm.
  The boxes span the interquartile range, the black lines mark the
  medians and the whiskers extend from the minimum to the maximum.}
  \label{fig:algorithms}
\end{figure}

\textbf{Evolution of the predicted HV.}\enspace
Figure~\ref{fig:algorithms}(a) compares the evolution of the median
predicted HV for the six optimization algorithms using the Geo-FNO
ensemble ($N_{\mathrm{train}}=1{,}024$). During the early stages of
the search, the predicted HV increases most rapidly for MOGWO,
although subsequent improvements are relatively limited. After
approximately 400 surrogate evaluations, MOEA/D overtakes MOGWO and
maintains the highest median predicted HV throughout the remainder of
the search. NSDE initially progresses more slowly but gradually closes
the gap with MOEA/D. As shown in Fig.~\ref{fig:algorithms}(b), MOEA/D
and NSDE achieve the two highest median values of the final predicted
HV, at 0.2975 and 0.2966, respectively. The difference between these
two medians is small compared with the variation across the 10 runs
for either algorithm.

\begin{figure}[htbp]
  \centering
  \includegraphics[width=.99\linewidth]{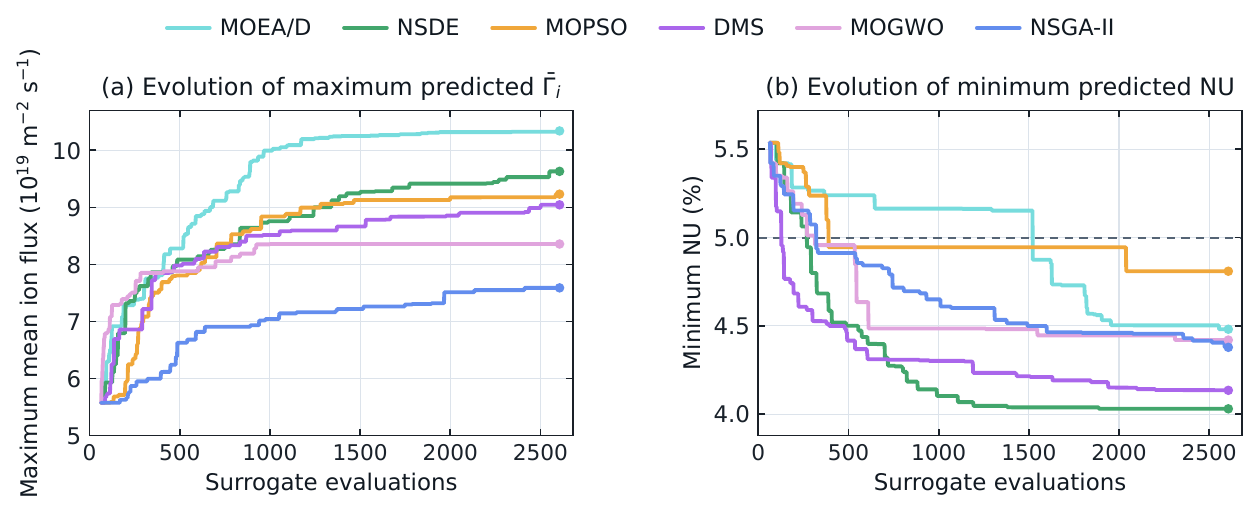}
  \caption{Evolution of (a)~the highest predicted mean ion flux and
  (b)~the lowest predicted NU among all designs evaluated up to each
  stage of the search. The two extrema are determined separately in
  each run and the curves show their medians over 10 runs. The dashed
  line marks $\NU=5\%$.}
  \label{fig:search_extremes}
\end{figure}

\begin{figure}[htbp]
  \centering
  \includegraphics[width=.99\linewidth]{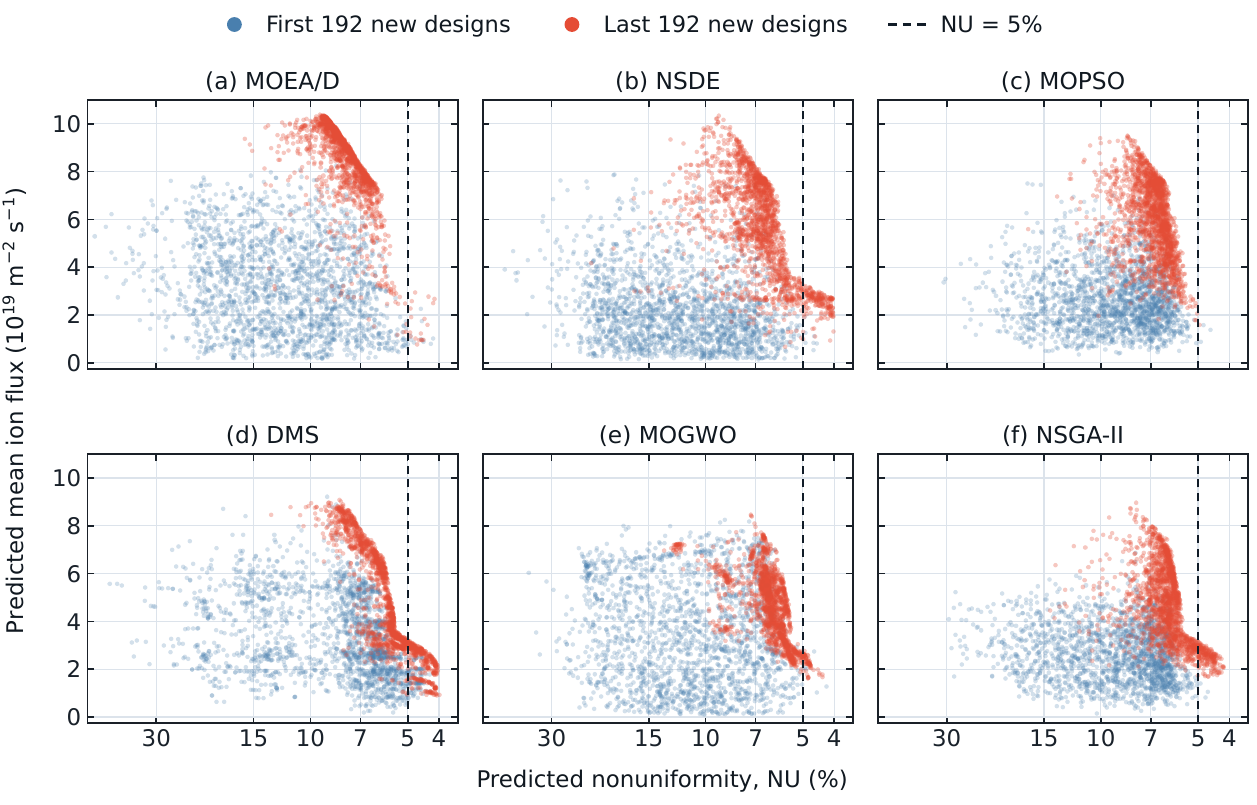}
  \caption{Predicted mean ion flux and NU for the first and last
  192 candidate designs evaluated in each run after initialization.
  Each panel combines all 10 runs of one algorithm.}
  \label{fig:search_locations}
\end{figure}

\textbf{Exploration of the objective space.}\enspace
Since HV measures the overall quality of a Pareto front, similar HV
values can be obtained by improving different regions of the front.
Figure~\ref{fig:search_extremes} shows the evolution of the maximum
predicted mean ion flux and the minimum predicted NU during the search.
In the early stages, the mean ion flux increases most rapidly with
MOGWO, whereas NU decreases most rapidly with DMS. As the search
proceeds, distinct differences emerge between MOEA/D and NSDE despite
their similar final HV values. For all 10 initial populations, a higher
maximum mean ion flux is obtained with MOEA/D and a lower minimum NU
with NSDE. These differences are also reflected in the distribution
of candidate designs in Fig.~\ref{fig:search_locations}. At later
stages of the search, most candidates generated by MOEA/D are
concentrated near the high-flux end of the front, whereas NSDE
continues to explore both ends. Among the candidate designs shown
in red in Fig.~\ref{fig:search_locations}, the fraction satisfying
$\widehat{\NU}\leq5\%$ is 9.7\% for NSDE and 0.9\% for MOEA/D.

\begin{figure}[htbp]
  \centering
  \includegraphics[width=.99\linewidth]{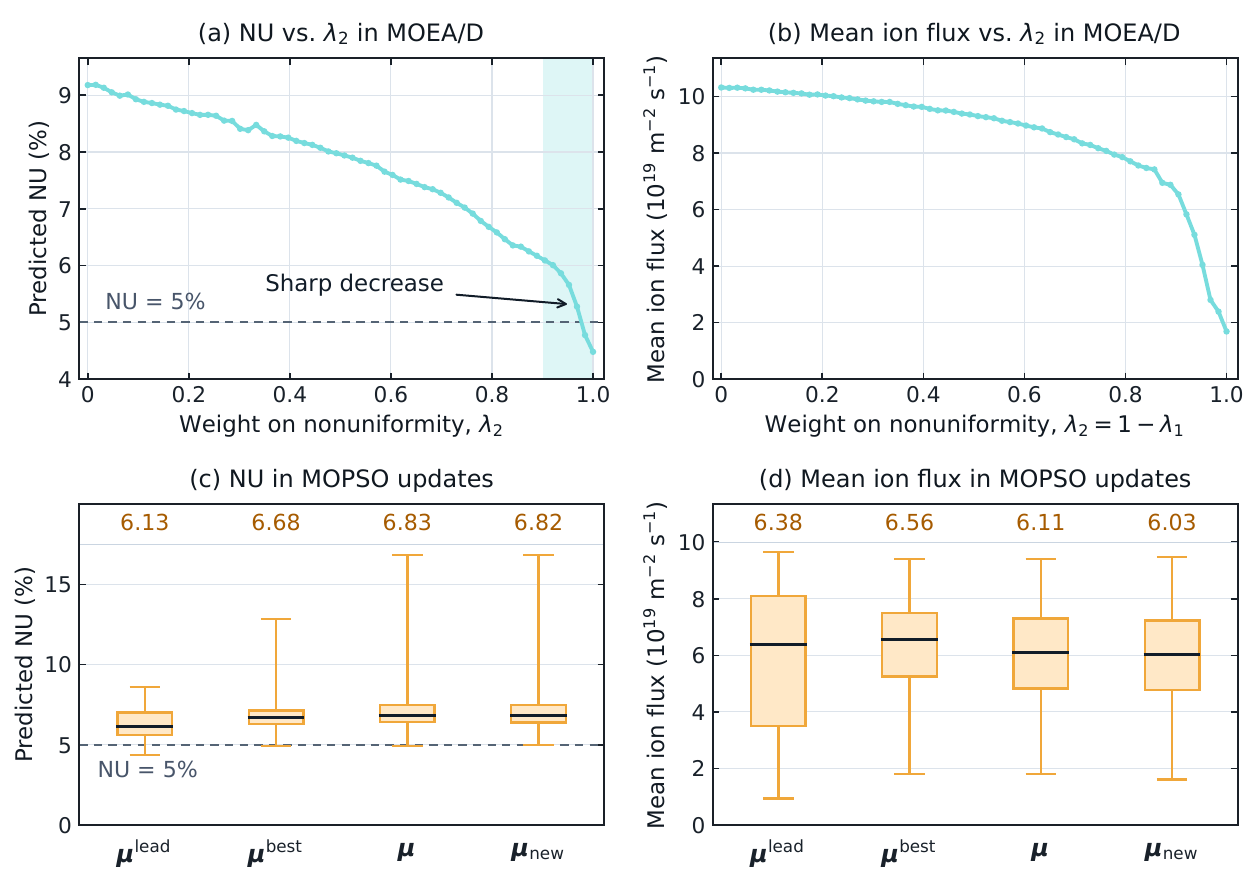}
  \caption{Predicted (a)~NU and (b)~mean ion flux for the final
  design at each MOEA/D weight pair. The curves show the medians over
  10 runs. For MOPSO, the distributions
  of (c)~predicted NU and (d)~mean ion flux are shown for the leader
  $\boldsymbol{\mu}^{\mathrm{lead}}$, the personal best
  $\boldsymbol{\mu}^{\mathrm{best}}$ and the particle positions before
  and after each update, $\boldsymbol{\mu}$ and $\boldsymbol{\mu}_{\mathrm{new}}$.
  The box plots include the last 192 new designs from each of 10 runs.
  The numbers above the boxes give the medians.}
  \label{fig:search_strategy}
\end{figure}

\textbf{Influence of the search strategy.}\enspace
The differences in search behavior observed in
Figs.~\ref{fig:algorithms}--\ref{fig:search_locations} can be partly
explained by the characteristics of the individual optimization algorithms.
\begin{itemize}
  \item \textbf{MOEA/D.}\enspace
  As described in Section~\ref{sec:search_protocol}, the relative
  importance of minimizing NU increases with the weight $\lambda_2$
  in Eq.~\eqref{eq:moead-scalar}. Although the 64 weight pairs are
  evenly spaced, the median predicted NU varies nonlinearly with
  $\lambda_2$. As shown in Fig.~\ref{fig:search_strategy}(a), it
  decreases gradually over most of the weight range and then drops
  sharply as $\lambda_2$ approaches unity. For $\lambda_2<0.5$, the
  median predicted mean ion flux remains close to its maximum
  (Fig.~\ref{fig:search_strategy}(b)). These trends help explain why
  most candidates in Fig.~\ref{fig:search_locations}(a) cluster near
  the high-flux end of the front late in the search.

  \item \textbf{NSDE.}\enspace
  On the one hand, nondominated sorting allows designs with different
  trade-offs between mean ion flux and NU to coexist in the population.
  On the other hand, the three designs in Eq.~\eqref{eq:nsde-donor}
  are randomly selected from the population, allowing designs from
  different regions of the Pareto front to participate in the generation
  of new candidates. Together, these two mechanisms help maintain
  population diversity and enable continued exploration of both the
  high-flux and low-NU regions, as observed in
  Figs.~\ref{fig:search_extremes} and~\ref{fig:search_locations}(b).

  \item \textbf{MOPSO.}\enspace
  According to Eq.~\eqref{eq:mopso-velocity}, the motion of a particle
  from $\boldsymbol{\mu}$ to $\boldsymbol{\mu}_{\mathrm{new}}$ depends
  on its previous velocity, its personal best position
  $\boldsymbol{\mu}^{\mathrm{best}}$ and the position
  $\boldsymbol{\mu}^{\mathrm{lead}}$ of a leader selected from the
  external archive. As shown in
  Fig.~\ref{fig:search_strategy}(c,d), the selected leaders generally
  exhibit lower NU than the personal best positions, while the medians
  of both objectives change little after the position update. In the final stage
  of the search, 7.9\% of the selected leaders satisfy
  $\widehat{\NU}\leq5\%$, whereas only 0.05\% of the newly generated
  designs meet this requirement. These results suggest that MOPSO can
  identify and retain low-NU designs but has a limited ability to
  generate additional designs in this region, consistent with the
  distribution observed in Fig.~\ref{fig:search_locations}(c).

  \item \textbf{DMS.}\enspace
  By varying one design parameter at a time, DMS allows favorable
  combinations of the remaining parameters to be preserved. Furthermore,
  the reduction in step size following an unsuccessful search enables
  finer exploration around existing nondominated designs. These
  characteristics facilitate continued exploration of the low-NU
  region. Among the candidates shown in red in
  Fig.~\ref{fig:search_locations}(d), 22.1\% satisfy
  $\widehat{\NU}\leq5\%$, the highest proportion among the six algorithms.
\end{itemize}

\subsubsection{Solver verification of the predicted Pareto fronts}
\label{sec:solver_verification}

As shown in Fig.~\ref{fig:algorithms}(b), the highest median predicted
HV values are obtained with MOEA/D and NSDE. However, the discrepancies
between the predicted and solver-verified Pareto fronts observed in
Section~\ref{sec:effectiveness} raise the question of whether these
algorithms retain their advantage after solver verification.

\begin{figure}[H]
  \centering
  \includegraphics[width=.99\linewidth]{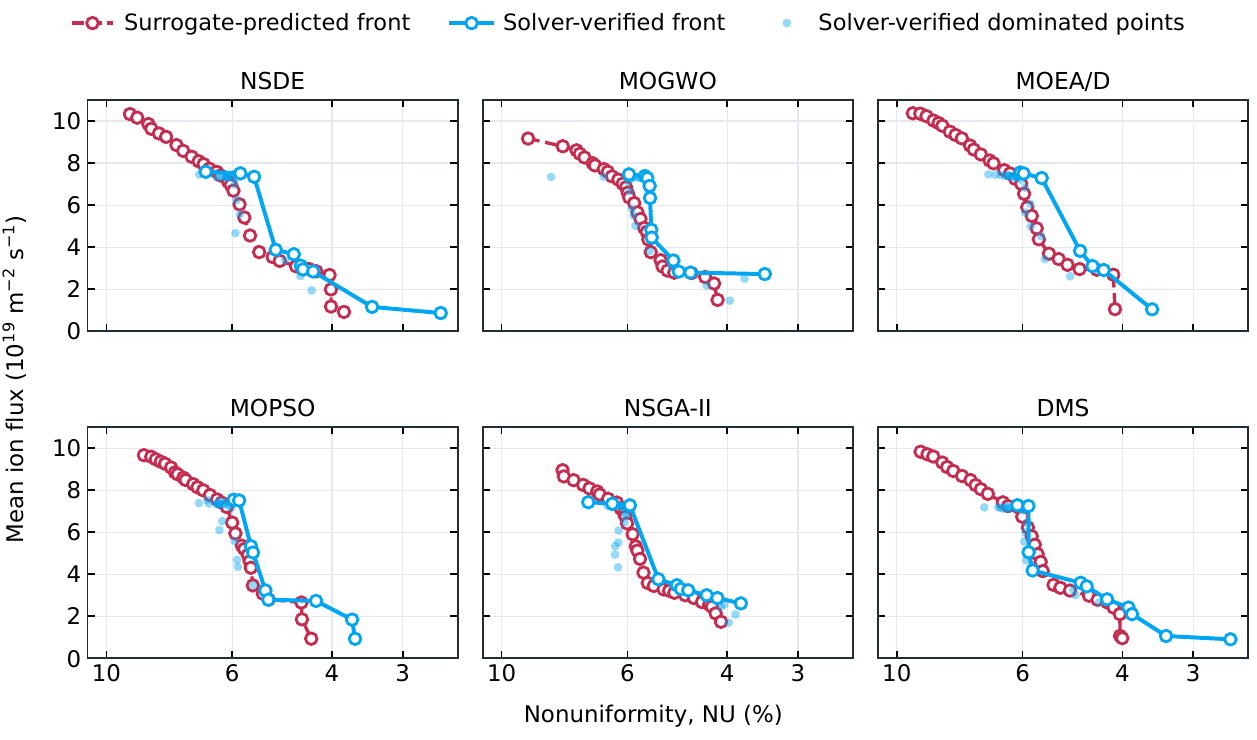}
  \caption{Surrogate-predicted and solver-verified Pareto fronts for
  the six optimization algorithms. Filled dots indicate designs that
  become dominated after verification.}
  \label{fig:method_fronts}
\end{figure}

\textbf{Predicted and solver-verified Pareto fronts.}\enspace
Figure~\ref{fig:method_fronts} compares the predicted and simulated
objective values for the $N_{\mathrm{ver}}=30$ designs selected per
algorithm. The maximum mean ion flux is overestimated for all six
algorithms. After verification, the range of these maxima narrows
from $(8.95\text{--}10.37)\times\fluxunit$ to
$(7.28\text{--}7.59)\times\fluxunit$. The predicted and verified
fronts agree more closely for NSGA-II than for MOEA/D and NSDE.
This may partly reflect the more limited exploration of the high-flux
region by NSGA-II. By exploring this region more extensively, NSDE
incurs a greater risk of selecting designs whose performance is
overestimated by the surrogate, yet also identifies better-performing
designs as confirmed by the fluid simulations.

\textbf{Solver-verified performance.}\enspace
As shown in Table~\ref{tab:optimizers}, both NSDE and MOEA/D outperform
NSGA-II on all three metrics after solver verification. The highest
HV is obtained with NSDE, although the
verified HV values for NSDE, MOGWO and MOEA/D differ by less than
1.5\%. For MOEA/D, the large gap between predicted and verified HV
may partly reflect the concentration of the search at the high-flux
end of the front (Fig.~\ref{fig:search_locations}(a)), where the
attainable flux is overestimated. Of the 30 designs selected with
MOEA/D, the 10 with the highest predicted mean ion fluxes are all
dominated after verification and thus contribute nothing to the
verified HV. Under the prescribed nonuniformity limit of 5\%, however,
MOEA/D achieves the highest mean ion flux of $3.822\times\fluxunit$.
NSDE ranks second at $3.662\times\fluxunit$, only 4.2\% lower.

\begin{table}[htbp]
  \centering
  \caption{Predicted and solver-verified performance of the six algorithms.
  Mean ion flux is given in $\fluxunit$.}
  \label{tab:optimizers}
  \renewcommand{\arraystretch}{1.12}
  \setlength{\tabcolsep}{4pt}
  \begin{tabular*}{\linewidth}{@{\extracolsep{\fill}}lcccc@{}}
    \toprule
    \multirow{2}{*}{Algorithm}
    & Surrogate-predicted
    & \multicolumn{3}{c}{Solver-verified}\\
    \cmidrule(lr){2-2}\cmidrule(l){3-5}
    & Median $\HV\,{\uparrow}$
    & $\HV\,{\uparrow}$ & $\bar\Gamma_{i,\NU\leq5\%}\,{\uparrow}$
    & $\IGD^{+}\,{\downarrow}$\\
    \midrule
    NSDE    & 0.2966 & \textbf{0.2686} & 3.662 & 0.2020 \\
    MOGWO   & 0.2509 & 0.2653 & 3.366 & \textbf{0.2019} \\
    MOEA/D  & \textbf{0.2975} & 0.2648 & \textbf{3.822} & 0.2159 \\
    MOPSO   & 0.2735 & 0.2520 & 2.732 & 0.2332 \\
    NSGA-II & 0.2382 & 0.2465 & 3.477 & 0.2276 \\
    DMS     & 0.2727 & 0.2433 & 3.593 & 0.2229 \\
    \bottomrule
  \end{tabular*}
\end{table}

\textbf{Recommended optimization algorithms.}\enspace
For the CCP system considered here, NSDE is recommended for exploring
the trade-off between mean ion flux and uniformity. When the objective
is to maximize the mean ion flux subject to $\NU\leq5\%$, MOEA/D is
preferred.

\subsubsection{Training data coverage and surrogate accuracy on the predicted Pareto fronts}
\label{sec:training_coverage}

\begin{figure}[htbp]
  \centering
  \includegraphics[width=.99\linewidth]{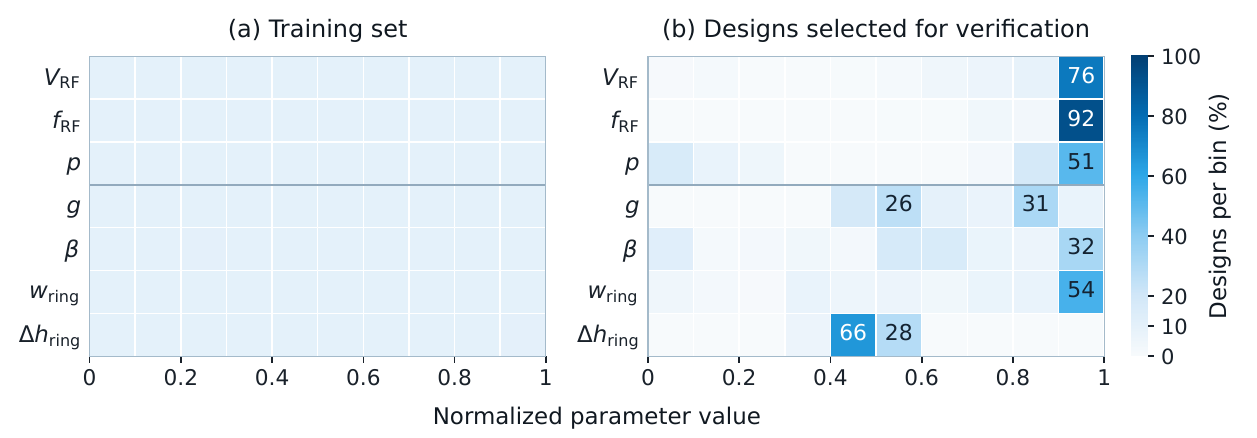}
  \caption{Distributions of the seven design parameters for (a) the
  1,024 training designs and (b) the $30\times 6$ designs selected for
  verification (30 per algorithm). Each parameter range is divided into ten
  bins, spaced logarithmically for pressure and linearly for the other
  parameters. Colors indicate the percentage of designs per bin, with
  values of 20\% or more labeled.}
  \label{fig:parameter_distributions}
\end{figure}

\textbf{Training data coverage.}\enspace
The overestimation of the maximum mean ion flux for all six algorithms
may partly reflect the scarcity of training data in the high-flux region.
As shown in Fig.~\ref{fig:parameter_distributions}(a), the training
designs are distributed nearly uniformly along each normalized parameter
axis. However, the 30 designs selected for verification from each of the
six predicted Pareto fronts in Fig.~\ref{fig:method_fronts} tend to
cluster near the upper bounds of $V_{\mathrm{RF}}$, $f_{\mathrm{RF}}$
and $p$ (Fig.~\ref{fig:parameter_distributions}(b)). This trend is
consistent with the positive correlations between $\bar\Gamma_i$ and
these three parameters reported in Section~\ref{sec:wafer}.
Furthermore, approximately 49\% of these designs have all three operating
parameters in the upper 10\% of their respective normalized ranges,
while none of the 1,024 training designs falls in this region.

\begin{figure}[H]
  \centering
  \includegraphics[width=.99\linewidth]{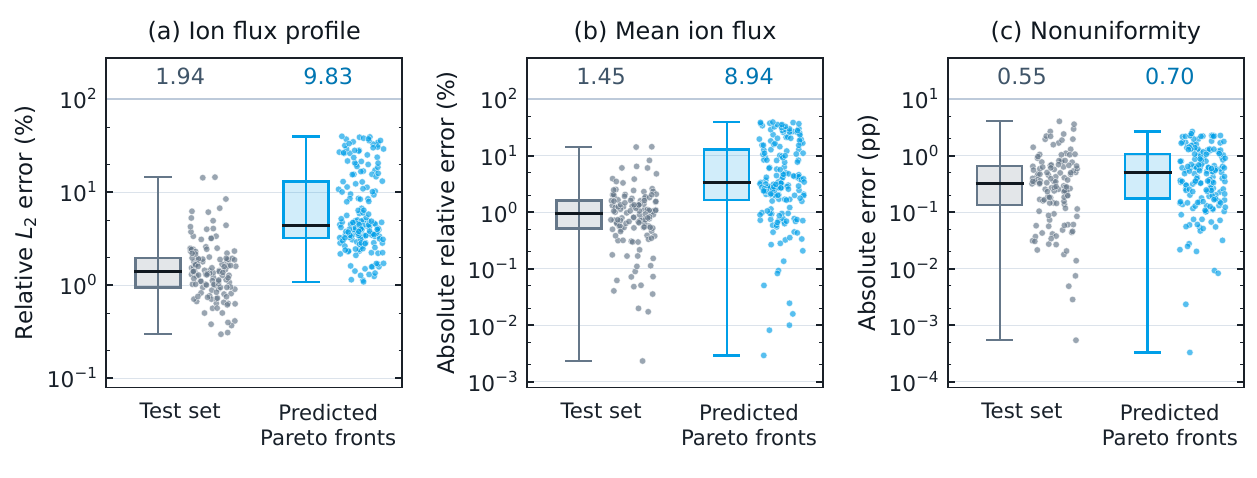}
  \caption{Geo-FNO prediction errors for the 128 test cases and the $30\times 6$
  designs selected from the predicted Pareto fronts. Each dot represents
  one design. Boxes span the interquartile range, black lines mark the
  medians, and whiskers extend from the minimum to the maximum. The
  numbers above the boxes are arithmetic means. Errors in $\NU$ are
  given in percentage points (pp).}
  \label{fig:front_prediction_errors}
\end{figure}

\textbf{Surrogate prediction errors.}\enspace
Figure~\ref{fig:front_prediction_errors} compares the prediction errors
of the Geo-FNO ensemble for the test cases and the designs selected
from the predicted Pareto fronts. The mean relative $L_2$ error in
the ion flux profile increases from 1.94\% to 9.83\%
(Fig.~\ref{fig:front_prediction_errors}(a)).
The mean absolute relative error in $\bar\Gamma_i$ increases more than
sixfold, whereas the mean absolute error in $\NU$ increases by only
0.15~percentage points (Fig.~\ref{fig:front_prediction_errors}(b,c)).
Furthermore, all verified designs with a relative $L_2$ error exceeding
10\% lie in the region identified above. In each of these cases, the ion
flux is overestimated across the entire wafer.
The test results thus give an overly optimistic estimate of surrogate
accuracy on the predicted Pareto fronts.
Section~\ref{sec:data} therefore examines whether a fixed simulation
budget can be used more efficiently by sampling preferentially near
these fronts.

\subsection{Data efficiency and adaptive sampling}
\label{sec:data}

\textbf{Adaptive sampling strategy.}\enspace
To improve training data coverage in the regions identified in
Section~\ref{sec:training_coverage}, additional training designs are
preferentially sampled near the predicted Pareto front. For each initial
training set size $N_{\mathrm{train}}^{(0)}\in\{64,128,256,512\}$,
two rounds of adaptive sampling are performed, each adding
$\Delta N=0.5N_{\mathrm{train}}^{(0)}$ designs. In each round,
a local neighborhood is defined around each design on the
current predicted Pareto front obtained with NSDE. Within each
neighborhood, the seven design variables, normalized to $[0,1]$ as
in Section~\ref{sec:search_protocol}, may each differ from their
respective values at the center by at most 0.1. Of the additional
designs, 75\% are selected from the union of these neighborhoods,
while the remaining 25\% are selected from the entire design space
to maintain global coverage. After each round, five Geo-FNO models
are independently retrained on the expanded dataset, and the
optimization is repeated using the ensemble-averaged ion flux profiles.

\begin{table}[htbp]
  \centering
  \caption{Cumulative training set sizes $N_{\mathrm{train}}$ at each
  sampling stage. The initial set of 1,024 designs serves as a reference
  and is not expanded.}
  \label{tab:training-sizes}
  \renewcommand{\arraystretch}{1.1}
  \setlength{\tabcolsep}{12pt}
  \begin{tabular}{lccccc}
    \toprule
    Initial & 64  & 128 & 256 & 512   & 1,024 \\
    \midrule
    Round 1 & 96  & 192 & 384 & 768   & --    \\
    Round 2 & 128 & 256 & 512 & 1,024 & --    \\
    \bottomrule
  \end{tabular}
\end{table}

\begin{figure}[htbp]
  \centering
  \includegraphics[width=.99\linewidth]{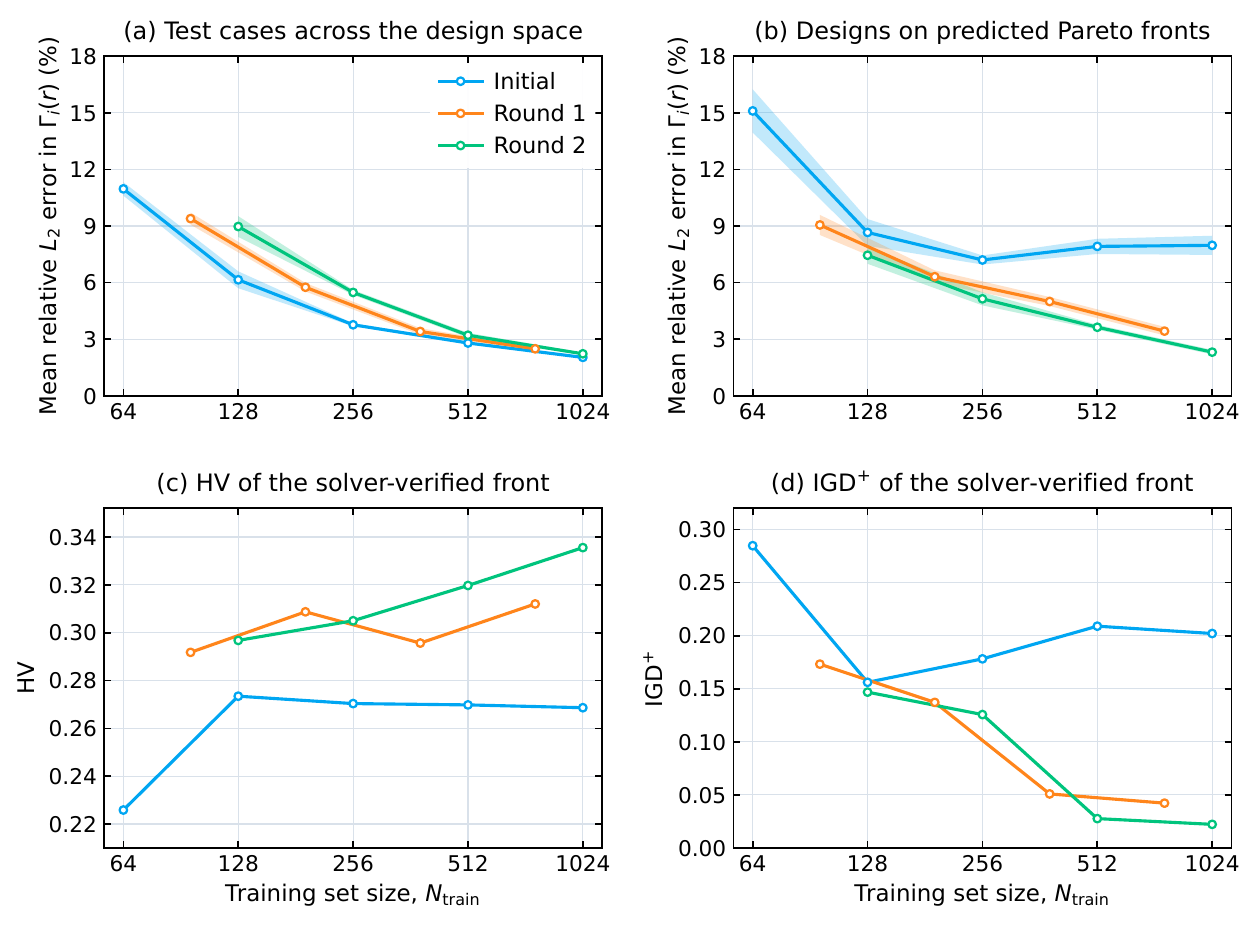}
  \caption{Effects of training set size and adaptive sampling on Geo-FNO
  prediction accuracy and NSDE performance.
  The mean relative $L_2$ error in $\Gamma_i(r)$ is evaluated for
  (a) the test cases and (b) the solver-verified designs selected from
  the predicted Pareto fronts. In (a,b), lines show the mean across
  five training seeds and shaded bands indicate $\pm$ one standard
  deviation. Panels (c) and (d) show the HV and $\IGD^{+}$ of the
  solver-verified front for each training set, respectively.}
  \label{fig:data-efficiency}
\end{figure}

\textbf{Surrogate prediction accuracy.}\enspace
Figure~\ref{fig:data-efficiency} compares the prediction errors in the
ion flux profiles for (a) the test cases and (b) the solver-verified
designs selected from the predicted Pareto fronts. For the initial
models trained on space-filling samples, the mean relative $L_2$ error
on the test set decreases continuously with increasing training set
size. However, the error on the designs selected from the predicted
fronts remains between 7\% and 8\% as $N_{\mathrm{train}}$ increases
from 256 to 1,024. With adaptive sampling, this error decreases
consistently over the two rounds for all four initial training set
sizes. At $N_{\mathrm{train}}=1{,}024$, the two sampling strategies
yield similar test errors (2.04\% and 2.23\%), whereas adaptive
sampling reduces the error on the designs selected from the predicted
fronts from 7.98\% to 2.32\%. This improvement can be partly attributed
to the increased training data coverage in the high-flux region
identified in Section~\ref{sec:training_coverage}. Among the 512
additional training designs, 168 have all three operating parameters
in the upper 10\% of their respective normalized ranges, whereas none
of the 1,024 space-filling samples falls in this region.

\begin{figure}[htbp]
  \centering
  \includegraphics[width=.99\linewidth]{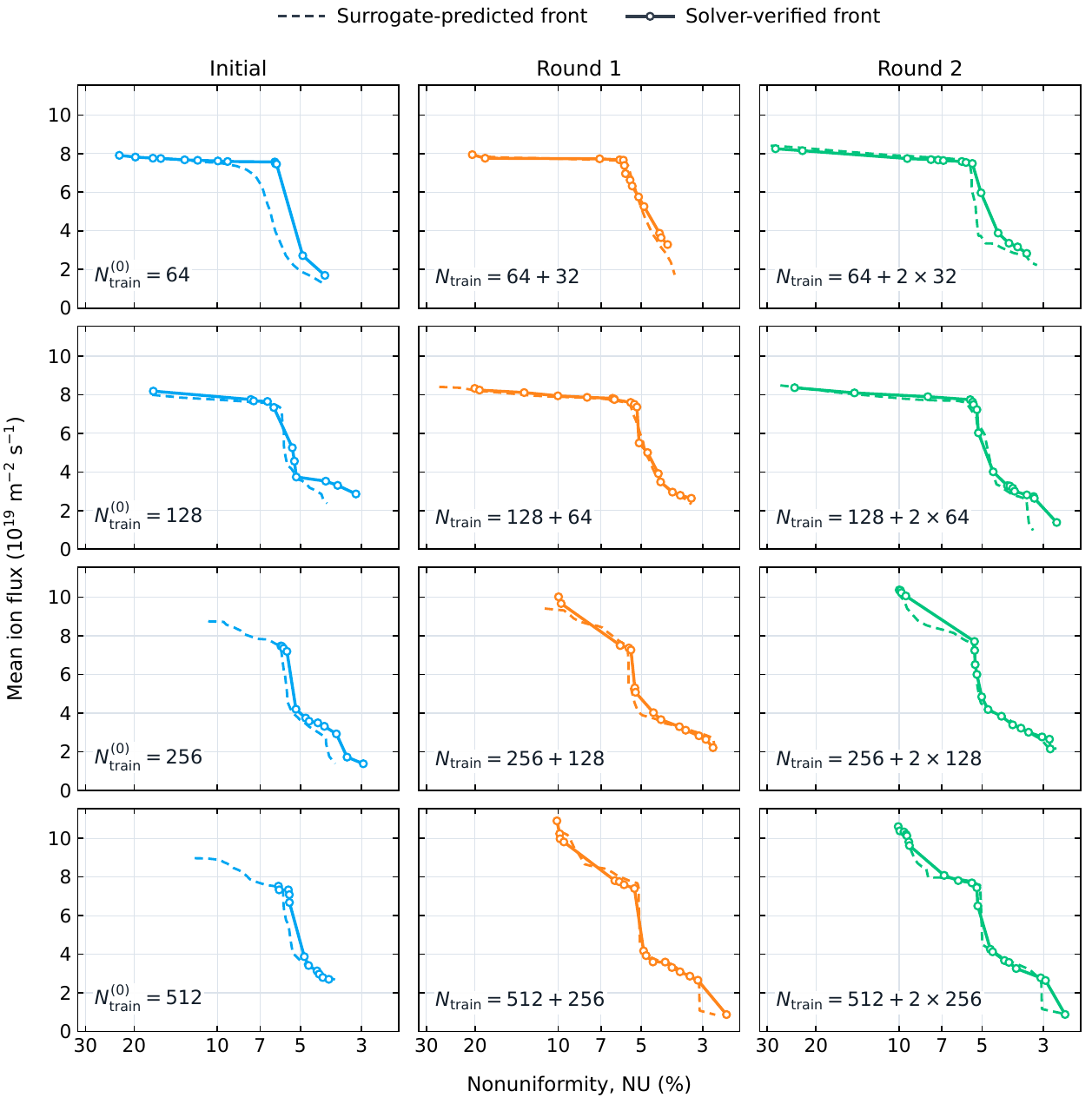}
  \caption{Surrogate-predicted and solver-verified Pareto fronts for NSDE
  before and after each round of adaptive sampling. From top to bottom,
  the initial training sets contain 64, 128, 256 and 512 designs.
  In each panel, both fronts are constructed from the same 30 designs,
  and $N_{\mathrm{train}}$ denotes the cumulative training set size.}
  \label{fig:nsde-front-evolution}
\end{figure}

\textbf{Solver-verified optimization performance.}\enspace
Despite the continuous decrease in test error, the verified HV remains
nearly unchanged at approximately 0.27 as the number of space-filling
samples increases from 128 to 1,024. In contrast, the first round of
adaptive sampling increases HV and reduces $\IGD^{+}$ for all four
initial training set sizes (Fig.~\ref{fig:data-efficiency}(c,d)).
As shown in Fig.~\ref{fig:nsde-front-evolution}, these improvements
occur in different regions of the Pareto front. For
$N_{\mathrm{train}}^{(0)}=64$ and 128, higher mean ion fluxes are
achieved near the prescribed nonuniformity limit of 5\%. For
$N_{\mathrm{train}}^{(0)}=256$ and 512, the verified fronts extend
considerably toward higher ion fluxes, with the maximum mean ion flux
increasing from approximately $7.5\times\fluxunit$ to over
$1.0\times10^{20}\,\mathrm{m}^{-2}\,\mathrm{s}^{-1}$. After the second
round of adaptive sampling, $\IGD^{+}$ decreases further in all four
cases, while substantial improvements in HV are observed mainly for
the two larger initial training sets. Notably, after two rounds of
adaptive sampling, higher HV and lower $\IGD^{+}$ values are obtained
for all four initial training set sizes compared with the initial
dataset of 1,024 designs. Even the smallest training set, containing
only 128 designs after two rounds, achieves better optimization
performance with one-eighth of the training data.

\section{Conclusions}
\label{sec:conclusions}

In this study, a Geo-FNO ensemble was employed to optimize operating
conditions and reactor geometry for a single-frequency argon CCP, with
the objectives of maximizing the mean ion flux to the wafer and
minimizing its radial nonuniformity. Among the six optimization
algorithms investigated, NSDE achieved the highest HV
after verification with the fluid solver. Under a prescribed
nonuniformity limit of 5\%, however, MOEA/D achieved the highest mean
ion flux of $3.822\times\fluxunit$, nearly twice the maximum feasible
value in the original dataset.

Improved surrogate accuracy on the test set did not necessarily
translate into better optimization performance. With 1,024 training
samples, space-filling and adaptive sampling yielded similar test
errors, whereas adaptive sampling reduced the mean relative $L_2$
error in the ion flux profiles near the predicted Pareto fronts from
7.98\% to 2.32\%. After two rounds of adaptive sampling, even 128
training samples yielded a higher verified HV than 1,024 space-filling
samples. These results highlight the importance of training data
coverage in the regions explored by the optimizer for data-efficient
plasma process design.

The present study is limited to a single-frequency CCP in pure argon.
Future work should extend the investigation to multifrequency discharges
and reactive gas mixtures, with experimental validation to assess whether
improvements in ion flux and uniformity translate into higher etch rates
and better etch uniformity across the wafer.

\section*{Acknowledgements}

This work was supported in part by Huawei Technologies Co., Ltd.
Computational resources and technical support were provided by the
Theory Lab, Huawei Leibniz Research Center.

\section*{Competing interests}

Authors affiliated with Huawei Technologies Co., Ltd. include employees
and interns of the company. The authors declare no other competing
financial interests or personal relationships that could have influenced
the work reported in this paper.

\section*{Data availability}

The data that support the findings of this study are available from the
corresponding author upon reasonable request.

\appendix
\section{Effect of Reactor Geometry on Ion Density}
\label{app:wafer-density}
\setcounter{figure}{0}
\renewcommand{\thefigure}{\thesection\arabic{figure}}
\renewcommand{\theHfigure}{\theHsection.\arabic{figure}}

\begin{figure}[H]
  \centering
  \includegraphics[width=.92\linewidth]{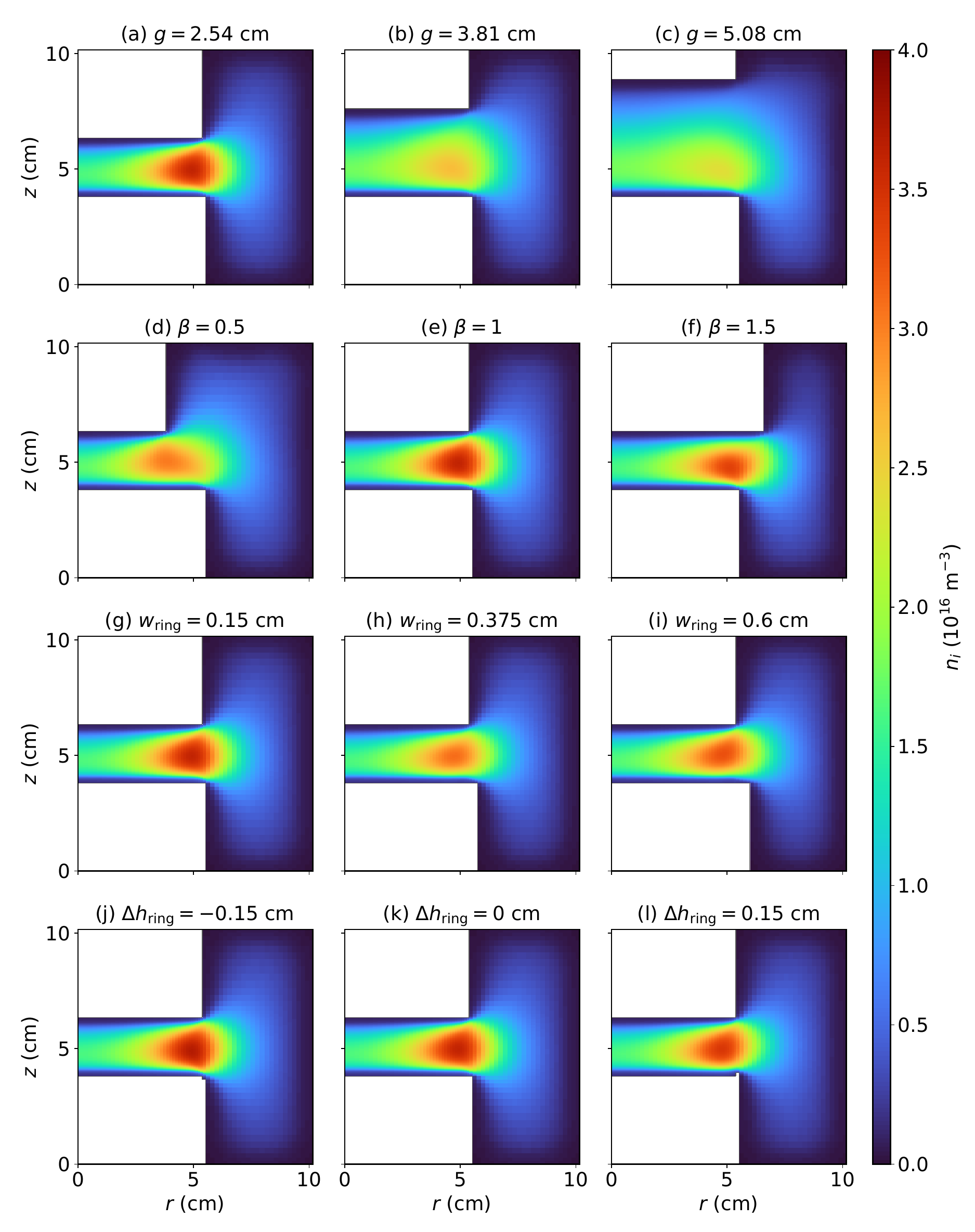}
  \caption{Cycle-averaged ion density at 0.10~Torr, 200~V and 54.24~MHz
  for the geometries in Fig.~\ref{fig:wafer-profiles}. The rows show
  the effects of (a)--(c)~electrode gap, (d)--(f)~electrode area ratio,
  (g)--(i)~focus-ring width and (j)--(l)~focus-ring height.}
  \label{fig:wafer-density}
\end{figure}

\section{Geo-FNO Architecture and Optimization Settings}
\label{app:settings}
\setcounter{table}{0}
\renewcommand{\thetable}{\thesection\arabic{table}}
\renewcommand{\theHtable}{\theHsection.\arabic{table}}

\begin{table}[H]
 \centering\small
 \caption{Network architecture and training settings shared by all Geo-FNO models.}
 \label{tab:network}
 \begin{tabularx}{\linewidth}{@{}l>{\raggedright\arraybackslash}X@{}}
 \toprule
 \multicolumn{2}{@{}l@{}}{\textbf{Network architecture}} \\
 \midrule
 Fourier layers & Two geometric layers and three intermediate layers, 48 channels each \\
 Grid and modes & $130\times40$ grid, $16\times8$ Fourier modes (axial $\times$ radial), no padding \\
 Activation & GELU after the first four Fourier layers and in both decoders \\
 Decoder widths & $48$--$48$--$1$ for the wafer ion flux and $48$--$48$--$4$ for the plasma fields \\
 Trainable parameters & 2.996 million, counting each complex coefficient once \\
 \midrule
 \multicolumn{2}{@{}l@{}}{\textbf{Training settings}} \\
 \midrule
 Optimizer & AdamW~\cite{loshchilov2019adamw}, batch size 1, weight decay $10^{-4}$, gradient norm clipped at 5 \\
 Initial learning rates & $2\times10^{-5}$ for the coordinate map and $2\times10^{-4}$ for the remaining weights \\
 Learning rate schedule & Plateau reduction by a factor of 0.5, patience of 3 checks, minimum $10^{-6}$ \\
 Training epochs & Minimum 300, maximum 5,000 \\
 Early stopping & Patience of 20 validation checks, relative improvement threshold $0.2\%$ \\
 \bottomrule
 \end{tabularx}
\end{table}

\begin{table}[H]
 \centering\small
 \caption{Search mechanisms and settings for the six optimization methods.
 Mutation probabilities and step sizes apply to individual coordinates
 in the unit design domain.}
 \label{tab:algorithms}
 \setlength{\tabcolsep}{5pt}
 \begin{tabularx}{\linewidth}{@{}l>{\raggedright\arraybackslash}p{.31\linewidth}>{\raggedright\arraybackslash}X@{}}
 \toprule
 Method & Search mechanism & Key settings \\
 \midrule
 NSGA-II & Binary tournaments, crossover and Gaussian mutation
 & Uniform mixing weights in $[0,1]$. Mutation probability $1/7$ and
 standard deviation 0.08.\\ \addlinespace[3pt]
 NSDE & DE variation with rank and crowding selection
 & DE/rand/1/bin with $F_{\mathrm{DE}}=0.5$ and crossover probability 0.9.\\
 \midrule
 MOEA/D & Weighted Tchebycheff subproblems
 & 64 evenly spaced weight pairs, with the zero weight at each
 endpoint replaced by $10^{-6}$.
 20 neighbors, neighborhood probability 0.9,
 at most two replacements per trial. NSDE variation followed by
 NSGA-II mutation.\\
 \midrule
 MOPSO & Personal best and archive leader
 & Archive size 64, binary crowding tournaments for leaders.
 $\omega=0.6$, $c_1=c_2=1.4$. The initial velocity is zero and each
 component is limited to $[-0.2,0.2]$.
 Gaussian mutation with probability 0.08 and standard deviation 0.06.\\ \addlinespace[3pt]
 MOGWO & Three leaders from an objective-space grid
 & Archive capacity 100, $10\times10$ grid. Cell selection weights
 scale as $m^{-4}$ for leadership and $m^2$ for removal, where $m$ is
 cell occupancy. The exploration coefficient decreases linearly from 2
 toward 0.\\
 \midrule
 DMS & Coordinate search with a separate step size per design
 & Initial step 1, unchanged on success and halved on failure.
 Out-of-bounds trials are skipped.\\
 \bottomrule
 \end{tabularx}
\end{table}

\end{document}